\documentclass[11pt]{article}

\usepackage[final]{acl}

\usepackage{times}
\usepackage{latexsym}

\usepackage[T1]{fontenc}

\usepackage[utf8]{inputenc}

\usepackage{microtype}

\usepackage{inconsolata}

\usepackage{graphicx}

\usepackage{booktabs}
\usepackage{tabularx}
\usepackage{array}
\usepackage{xcolor}
\definecolor{hRule}{HTML}{B2C5CB}
\usepackage{colortbl}
\usepackage{subcaption}
\usepackage{soul,graphicx}
\usepackage{multirow}
\usepackage{multicol}
\usepackage{adjustbox}
\usepackage{float}
\usepackage{amsmath}
\definecolor{ruleink}{RGB}{111,135,155}

\definecolor{tblblue}{RGB}{229,239,245}
\definecolor{tblblue2}{RGB}{242,247,250}
\definecolor{tblgreen}{RGB}{222,243,228}
\definecolor{tblorange}{RGB}{250,236,221}
\definecolor{tblgray}{RGB}{245,245,245}
\definecolor{tbltextgray}{RGB}{110,110,110}
\definecolor{tblrule}{RGB}{170,190,200}

\arrayrulecolor{tblrule}

\definecolor{promptplum}{HTML}{78546F}
\definecolor{promptrose}{HTML}{F8F2F6}
\definecolor{promptclay}{HTML}{A66549}
\definecolor{promptcream}{HTML}{FBF5EF}
\definecolor{promptink}{HTML}{40383E}
\usepackage[most]{tcolorbox}
\newtcolorbox{promptbox}[2][]{%
    enhanced,
    colback=promptrose,
    colframe=promptrose,
    coltext=promptink,
    coltitle=promptplum,
    fonttitle=\bfseries\scriptsize,
    fontupper=\scriptsize,
    fontlower=\scriptsize,
    title={#2},
    attach title to upper={\par\smallskip},
    boxrule=0pt,
    borderline west={2pt}{0pt}{promptplum},
    arc=1mm,
    left=4pt,
    right=4pt,
    top=3pt,
    bottom=3pt,
    boxsep=1pt,
    before skip=3pt,
    after skip=3pt,
    #1%
}

\newcommand{\promptfield}[1]{%
    \textcolor{promptplum}{\textbf{#1}}%
}

\newcommand{\best}[1]{\cellcolor{tblgreen}\textbf{#1}}

\newcommand{\na}{\textcolor{tbltextgray}{--}}

\definecolor{bitprimary}{HTML}{197A78}
\definecolor{bitsecondary}{HTML}{64748B}

\newcommand{\dataset}{%
    \textcolor{bitprimary}{\textbf{BIT}}%
    \textcolor{bitsecondary}{-\textsc{Corpus}}%
}

\graphicspath{{images/icons/}}

\newcommand{\modelicon}[1]{%
    \makebox[1.5em][c]{%
        \raisebox{-0.15em}{%
            \includegraphics[
                width=1.15em,
                height=1.15em,
                keepaspectratio
            ]{#1}%
        }%
    }\hspace{1.5pt}%
}

\newcommand{\noicon}{%
    \makebox[1.5em][c]{}\hspace{1.5pt}%
}

\definecolor{findingteal}{HTML}{197A78}

\newcommand{\finding}[2]{%
    \begin{tcolorbox}[
        colback=findingteal!5,
        colframe=findingteal,
        boxrule=0pt,
        leftrule=1.5pt,
        arc=0pt,
        boxsep=0pt,
        left=4pt,
        right=4pt,
        top=3pt,
        bottom=3pt,
        before skip=4pt,
        after skip=4pt
    ]
    \footnotesize
    \textcolor{findingteal}{\textbf{Finding #1.}} #2
    \end{tcolorbox}
}

\title{Can LLMs Translate What Words Don't Say? \\A Difficulty-Stratified Evaluation of Bangla Idiom Translation}

\author{
  Shuchismita Anwar\textsuperscript{1} \quad
  Nurul Labib Sayeedi\textsuperscript{2} \quad
  Md. Faiyaz Abdullah Sayeedi\textsuperscript{1} \quad
  Mousumi Akter\textsuperscript{3,4} \\[1em]
  \textsuperscript{1}BRAC University \quad
  \textsuperscript{2}United International University \quad
  \textsuperscript{3}Technical University Dortmund \\
  \textsuperscript{4}Research Center Trustworthy Data Science and Security \\
  \textbf{Correspondence:} \texttt{shuchismita.anwar@gmail.com, mousumi.akter@tu-dortmund.de}
}

\begin{document}

\def\sbng{\bngviii}
\def\tbng{\bngvi}
\def\bng{\bngx}
\def\lbng{\bngxiv}
\def\Lbng{\bngxviii}
\def\LBng{\bngxxii}
\def\hbng{\bngxxv}
\def\Hbng{\bngxxx}
\def\sbns{\bnsviii}
\def\tbns{\bnsvi}
\def\bns{\bnsx}
\def\lbns{\bnsxiv}
\def\Lbns{\bnsxviii}
\def\LBns{\bnsxxii}
\def\hbns{\bnsxxv}
\def\Hbns{\bnsxxx}
\def\sbnw{\bnwviii}
\def\tbnw{\bnwvi}
\def\bnw{\bnwx}
\def\lbnw{\bnwxiv}
\def\Lbnw{\bnwxviii}
\def\LBnw{\bnwxxii}
\def\hbnw{\bnwxxv}
\def\Hbnw{\bnwxxx}



\font\bngv=bang10 scaled 500
\font\bngvi=bang10 scaled 600
\font\bngvii=bang10 scaled 700
\font\bngviii=bang10 scaled 800
\font\bngix=bang10 scaled 900
\font\bngx=bang10
\font\bngxi=bang10 scaled 1100
\font\bngxii=bang10 scaled 1200
\font\bngxiv=bang10 scaled 1400
\font\bngxviii=bang10 scaled 1800
\font\bngxxii=bang10 scaled 2200
\font\bngxxv=bang10 scaled 2500
\font\bngxxx=bang10 scaled 3000

\font\bnsv=bangsl10 scaled 500
\font\bnsvi=bangsl10 scaled 600
\font\bnsvii=bangsl10 scaled 700
\font\bnsviii=bangsl10 scaled 800
\font\bnsix=bangsl10 scaled 900
\font\bnsx=bangsl10
\font\bnsxi=bangsl10 scaled 1100
\font\bnsxii=bangsl10 scaled 1200
\font\bnsxiv=bangsl10 scaled 1400
\font\bnsxviii=bangsl10 scaled 1800
\font\bnsxxii=bangsl10 scaled 2200
\font\bnsxxv=bangsl10 scaled 2500
\font\bnsxxx=bangsl10 scaled 3000

\font\bnwv=bangwd10 scaled 500
\font\bnwvi=bangwd10 scaled 600
\font\bnwvii=bangwd10 scaled 700
\font\bnwviii=bangwd10 scaled 800
\font\bnwix=bangwd10 scaled 900
\font\bnwx=bangwd10
\font\bnwxi=bangwd10 scaled 1100
\font\bnwxii=bangwd10 scaled 1200
\font\bnwxiv=bangwd10 scaled 1400
\font\bnwxviii=bangwd10 scaled 1800
\font\bnwxxii=bangwd10 scaled 2200
\font\bnwxxv=bangwd10 scaled 2500
\font\bnwxxx=bangwd10 scaled 3000


\def\*#1*#2{o\null{#2}{#1}}

\def\d#1{\oalign{\smash{#1}\crcr\hidewidth{$\!$\rm.}\hidewidth}}

\def\sh#1{\setbox0=\hbox{#1}%
     \kern-.02em\copy0\kern-\wd0
     \kern.04em\copy0\kern-\wd0
     \kern-.02em\raise.0433em\box0 }
\renewcommand{\bng}[1]{{\bngx #1}}
\maketitle

\begin{abstract}
Idiomatic expressions pose a persistent challenge in
machine translation due to their non-compositional
semantics, cultural grounding and contextual dependence.
Despite recent advances in large language models (LLMs),
idiomatic translation remains underexplored in
under-resourced languages such as Bangla.
We introduce the \textbf{B}angla \textbf{I}diom \textbf{T}ranslation Corpus
(\dataset{}), a human-centered, difficulty-stratified
benchmark for Bangla-to-English idiom translation,
comprising 2,023 contextualized entries with
12,138 human annotations, including 6,069 independent
English translations and 6,069 difficulty judgments,
complemented by 2,023 human-written Romanized Bangla
sentences and 2,023 native-speaker-verified
Chittagonian dialect sentences.
We evaluate eight LLMs across eight prompting strategies
alongside two neural machine translation baselines
using thirteen automatic metrics, complemented by
6,000 human evaluation ratings spanning figurative
adequacy, fluency, hallucination and omission.
Our results reveal that even with explicit idiomatic
knowledge, Hard idioms score 0.078--0.084 COMET points
below Easy idioms across linguistic representations.
Prompting effectiveness varies across input
representations and difficulty levels. Furthermore,
COMET reverses human translation preferences in
10.7\% of within-context comparisons, compared with
19.7\% for BLEU, highlighting the limitations of
automatic evaluation. \dataset{} provides a
human-grounded foundation for investigating figurative
meaning preservation across linguistic variations.
\end{abstract}

\section{Introduction}
\label{sec:introduction}

Idiomatic expressions are deeply rooted in the cultural
and linguistic characteristics of a language, which makes their
translation particularly challenging due to their
non-compositional semantics and contextual dependence.
For instance, the Bangla idiom \bng{Aakashkusum},
which literally refers to a flower in the sky, conveys the
concept of an unattainable dream. Depending on the context,
it may be translated as ``pipe dreams'' or ``imagining the impossible,'' which illustrates that \textit{preserving
figurative meaning does not necessarily require
preserving lexical form}. Despite advances in large
language models (LLMs), literal interpretations and
semantic distortions remain persistent challenges in
idiomatic translation~\cite{DBLP:conf/eacl/BaziotisMH23,yang2025evaluating}.

Recent studies have investigated idiomatic translation
across several languages, emphasizing the role of
linguistic knowledge, contextual information and
prompting strategies~\cite{10.1609/aaai.v38i17.29817,castaldo-monti-2024-prompting,
rezaeimanesh-etal-2025-large}.
However, research on Bangla idioms has primarily
focused on paraphrasing, span detection and meaning
identification~
\cite{DBLP:conf/lrec/SakhawatPAKMI26,DBLP:journals/corr/abs-2609-03410},
rather than translation into another language.
Furthermore, existing studies on regional Bangla
dialects highlight persistent challenges in processing
linguistic variation
\citep{mahjabin-etal-2025-human,niloy-etal-2026-meaning}.
These observations motivate evaluating idiomatic
translation beyond Standard Bangla, particularly
across Romanized and regional dialectal representations.

Beyond linguistic variation, two fundamental aspects
remain insufficiently explored:
\textit{whether providing the meaning of an idiom
is sufficient for its successful translation and
whether automatic evaluation metrics can reliably
recognize figurative meaning preservation}.
Addressing these questions requires accounting for
human-perceived translation difficulty, alternative
linguistic representations and the diversity of
valid reference translations.

To this end, we introduce \dataset{}, a human-centered,
difficulty-stratified benchmark for Bangla-to-English
idiom translation. The resource comprises 2,023 contextualized entries
with \textbf{12,138 human annotations}, consisting
of 6,069 independently written English translations
and 6,069 human-perceived difficulty judgments.
We further enrich the resource with 2,023 human-written
Romanized Bangla contexts and 2,023 native-speaker-verified
Chittagonian dialect contexts. The resource additionally
includes manually annotated idiomatic spans in Standard
Bangla and the Chittagonian dialect.

We evaluate eight LLMs and two neural machine
translation (NMT) baselines using eight prompting
strategies across three difficulty levels and three
linguistic representations. To examine whether
automatic evaluation reflects human perceptions of
translation quality, we complement thirteen automatic
metrics with \textbf{6,000 human evaluation ratings}
across four dimensions: figurative adequacy, fluency,
hallucination and omission. This design enables
analysis of both the capabilities of contemporary
translation systems and the limitations of existing
evaluation methods in assessing figurative language.

Our main contributions are:

\begin{itemize}

    \item \textbf{A human-centered, multi-reference
    idiom translation benchmark.}
    We introduce \dataset{}, comprising 2,023 contextualized
    entries supported by 12,138 human annotations,
    4,046 human-annotated and verified linguistic variants,
    and manually annotated idiomatic spans.

    \item \textbf{A difficulty- and variation-aware
    evaluation framework.}
    We systematically evaluate eight LLMs and two
    NMT baselines across three difficulty levels,
    three linguistic representations and eight
    prompting strategies, investigating the relationship
    between human-perceived difficulty, linguistic
    variation and explicit idiomatic knowledge.

    \item \textbf{A multidimensional human evaluation
    of figurative language translation.}
    We conduct \textbf{1,500 independent human reviews},
    comprising \textbf{6,000 individual ratings} across
    four dimensions: figurative adequacy, fluency,
    hallucination and omission. We further examine
    the reliability of thirteen automatic metrics in
    capturing human judgments of idiomatic translation
    quality.

\end{itemize}

\begin{figure*}[t]
    \centering
    \includegraphics[
        width=\textwidth,
        height=0.24\textheight
    ]{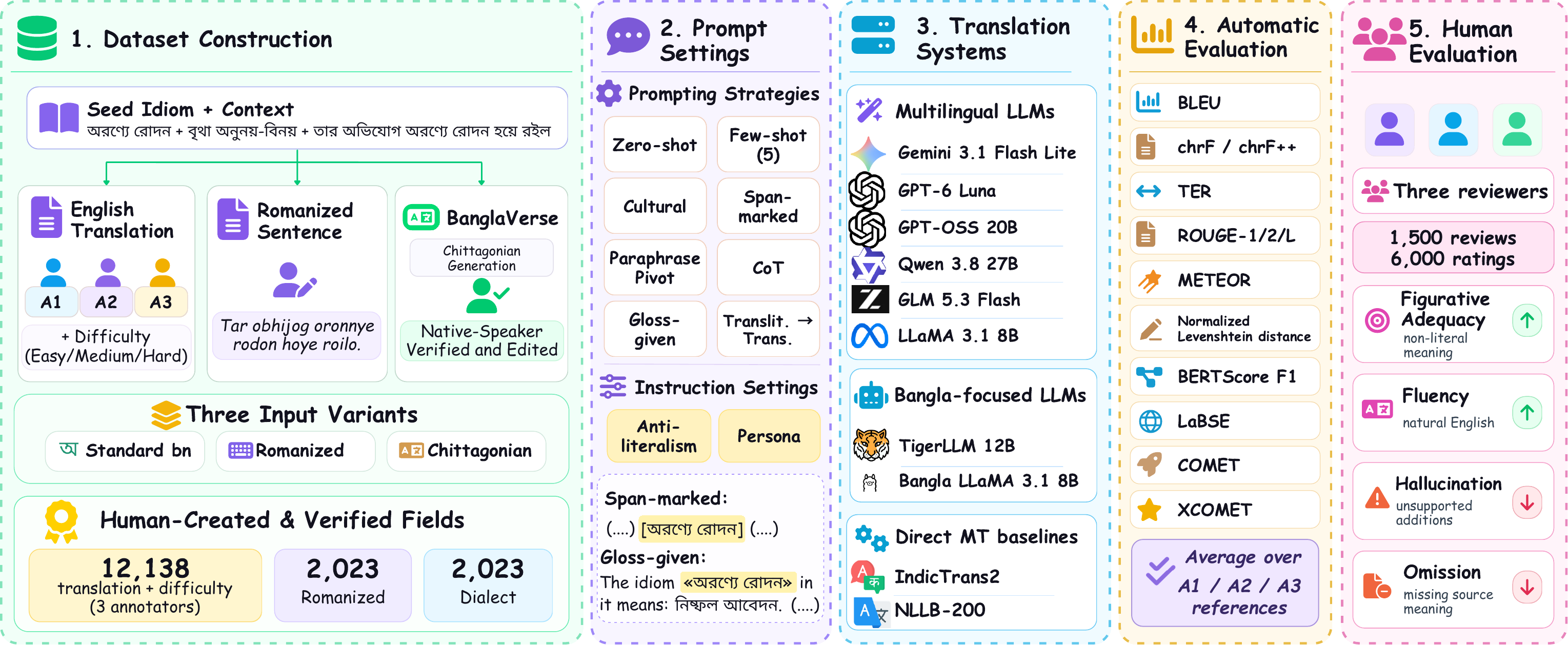}
    \caption{Overview of the five-stage \dataset{}
    methodology: dataset construction and human annotation,
    input representations, prompting strategies, translation
    systems and automatic and human evaluation.}
    \label{fig:methodology}
\end{figure*}

\section{Related Work}

\textbf{Idiom Resources and Data Construction.}
Idiom resources often require costly expert
annotation, motivating LLM-based construction.
\citet{arslan-etal-2025-using}
generate synthetic idiom corpora for
idiomaticity detection in four languages. Models trained
on synthetic data underperform those trained on human data
but outperform the generating LLM in a zero-shot setting
by 11 percentage points.
\citet{gao-etal-2026-llm-slm} propose Auto-IDEA,
where a large model generates parallel
idiomatic and plain sentences and a small model filters
low-quality pairs, producing CIP-200K with approximately
206K Chinese sentence pairs without human supervision.
\citet{10.1609/aaai.v38i17.29817}
construct IdiomKB, an LLM-generated
multilingual knowledge base whose retrieved figurative
meanings improve idiom translation in smaller models
such as BLOOMZ and Alpaca.
\citet{rezaeimanesh-etal-2025-large} release PersianIdioms,
containing 2,200 idioms with meanings,
700 with usage examples, to construct parallel
Persian--English idiom translation datasets.
These resources cover Chinese, Persian
and several European languages but lack Bangla, script
variants and difficulty labels. Our dataset addresses
this gap by pairing Bangla idioms with figurative meanings,
contexts in Bengali script and Romanized Bangla, English
translations and human-annotated difficulty levels.

\textbf{Evaluation of Idiomatic Language across Languages.}
CHENGYU-BENCH~\citep{DBLP:conf/emnlp/FuHYLD25} tests Chinese
idiom understanding and contextual usage.
\citet{yang2025evaluating} introduce IdiomEval,
a Chinese idiom translation error taxonomy
applied to 900 translation pairs from nine systems.
GPT-4 errs in 28\% of cases, often producing literal,
partial or missing translations, while standard metrics
correlate poorly with human idiom quality ratings.
\citet{DBLP:conf/eacl/BaziotisMH23}
propose targeted literal-error detection
methods for English-to-French and English-to-Spanish NMT.
\citet{castaldo-monti-2024-prompting}
show strong prompt sensitivity in
English-to-Italian LLM idiom translation.
\citet{thanh-nguyen-kordjamshidi-2025-dont}
outperform supervised Vietnamese--English
translation methods through few-shot in-context learning
with idiom and topic descriptions.
\citet{rezaeimanesh-etal-2025-large}
find that optimal Persian--English prompts
depend on model strength.
G-IdiomAlign~\citep{DBLP:conf/acl/YeSZCZW26} evaluates
cross-lingual idiom alignment across nine core languages,
excluding Bangla.
\citet{khan2025evaluating}
benchmark Urdu-to-English translation,
paraphrasing, span detection and back-translation.
\citet{DBLP:conf/acl/WangPMV25} evaluate proverb translation
for Bengali and four other languages.
Most studies examine a single prompting
setup or input form at a time. Our benchmark instead
systematically varies input script, linguistic assistance
and prompting regime under controlled conditions, with
difficulty-specific results.


\textbf{Bangla Idioms and Dialects.}
Research on Bangla idioms remains limited.
\citet{DBLP:conf/lrec/SakhawatPAKMI26}
evaluate models' understanding of Bengali
idioms' figurative meaning, while
\citet{DBLP:journals/corr/abs-2609-03410} evaluate LLMs on
Bangla idiom paraphrasing, span detection and multiple-choice
meaning identification. Neither study addresses
Bangla-to-English translation.
For regional dialects,
\citet{mahjabin-etal-2025-human}
construct a health-domain benchmark by
translating Standard Bangla consumer health questions into
Sylheti and Chittagonian, finding Chittagonian more challenging
for LLMs, with persistent terminology, numeral and idiom errors.
\citet{niloy-etal-2026-meaning}
evaluate eight open-source LLMs on
translation from fifteen Bangla dialects into Standard Bangla.
\citet{prama-2025-llms} propose Sylheti-CAP,
a prompting framework incorporating a
linguistic rulebook and a dictionary of 2,260 words and idioms,
improving Bangla-Sylheti translation and reducing hallucinations. These studies show that idioms are a persistent challenge, but they do not evaluate idiom translation directly. Our work is the first dedicated benchmark for Bangla-to-English idiom translation. It also studies Romanized Bangla, a common informal writing form and analyzes model errors across difficulty levels along with Chittagonian dialect sentences for these idiomatic contextual sentences.



\section{Dataset Construction: \dataset{}}
\label{Dataset-Construction}

\begingroup

\definecolor{labelwash}{RGB}{236,242,248}
\definecolor{headerwash}{RGB}{244,247,251}
\definecolor{voteswash}{RGB}{243,247,251}

\definecolor{greenhi}{RGB}{202,235,209}
\definecolor{bluehi}{RGB}{205,226,251}
\definecolor{amberhi}{RGB}{255,222,184}

\definecolor{greenink}{RGB}{30,105,57}
\definecolor{blueink}{RGB}{34,87,153}
\definecolor{amberink}{RGB}{144,76,34}
\definecolor{ruleink}{RGB}{111,135,155}

\font\compactbng=bang10 scaled 800
\renewcommand{\bng}[1]{{\compactbng #1}}

\setlength{\fboxsep}{0.35pt}

\newcommand{\BC}[1]{%
  \parbox[t]{\linewidth}{%
    \raggedright
    \setlength{\baselineskip}{10.8pt}%
    \strut #1\strut%
  }%
}

\newcommand{\EG}[1]{%
  {\normalfont\itshape\color{black!75}(#1)}%
}

\newcommand{\DE}[1]{{\color{greenink}\bfseries #1}}
\newcommand{\DM}[1]{{\color{blueink}\bfseries #1}}
\newcommand{\DHard}[1]{{\color{amberink}\bfseries #1}}

\begin{table*}[!t]
\centering

\fontsize{8.1}{9.2}\selectfont
\setlength{\tabcolsep}{3pt}
\renewcommand{\arraystretch}{0.96}
\arrayrulecolor{ruleink}

\resizebox{\textwidth}{!}{%
\begin{tabularx}{1.40\textwidth}{@{}
>{\columncolor{labelwash}
  \bfseries\raggedright\arraybackslash}
  p{.106\textwidth}
>{\hsize=.67\hsize\linewidth=\hsize
  \raggedright\arraybackslash}X
>{\hsize=1.15\hsize\linewidth=\hsize
  \raggedright\arraybackslash}X
>{\hsize=1.18\hsize\linewidth=\hsize
  \raggedright\arraybackslash}X
@{}}

\toprule


\rowcolor{headerwash}
Idiom
& \BC{\bng{gtr khaTaena}
  \EG{Body exertion}}
& \BC{\bng{Aakashkusum}
  \EG{Sky flower}}
& \BC{\bng{An/triTpuin}
  \EG{Inner pinching}} \\


Gloss
& \BC{\bng{pirshRm kra}
  \EG{To work hard}}
& \BC{\bng{Asm/bhb kl/pna}
  \EG{Impossible dream}}
& \BC{\bng{AlekK AenYr HrRdey Aaghat edya}
  \EG{To secretly hurt someone's feelings}} \\


Bangla
& \BC{%
  \colorbox{greenhi}{\bng{gtr na khaTael}}
  \bng{ruiT juTeb na.}}
& \BC{%
  \bng{{O}sb}
  \colorbox{bluehi}{\bng{Aakashkusum}}
  \bng{ebheb smy nSh/T ker labh en{I},
  bas/teb ipher Es.}}
& \BC{%
  \colorbox{amberhi}{\bng{An/triTpuin}}
  \bng{s/bbhab Aenk smy dam/ptY
  kleHr karn Hey dNNarhay.}} \\


Romanized
& \colorbox{greenhi}{\textbf{Gotor na khatale}}
  ruti jutbe na.
& Osob
  \colorbox{bluehi}{\textbf{akashkusum}}
  bhebe shomoy noshto kore labh nei,
  babostabe fire esho.
& \colorbox{amberhi}{\textbf{Ontortipuni}}
  shobhab onek shomoy dampotyo
  kolhoher karon hoye daray. \\


Chittagonian
& \BC{%
  \colorbox{greenhi}{\bng{gtr n khaTa{I}el}}
  \bng{ruiT ju{I}Teta ny.}}
& \BC{%
  \bng{iHya{I}n}
  \colorbox{bluehi}{\bng{Aakashkusum}}
  \bng{bhaibeyer smy nSh/T gir labh
  na{I} bas/tbt iphir Aa{I}eya.}}
& \BC{%
  \colorbox{amberhi}{\bng{An/triTpuin}}
  \bng{sWbhab bUt smy jama{I}-bUr
  ka{I}jYar karN A{I} ithyay.}} \\

\midrule


A1
& If you don't work hard, you won't
  get any bread. \DE{Easy}
& There's no point in wasting time
  imagining the impossible, come
  back to reality. \DM{Medium}
& The nature of unintentionally hurting
  someone's heart often becomes a cause
  of marital strife. \DHard{Hard} \\


A2
& You won't get your daily bread
  unless you put in some physical labor.
  \DE{Easy}
& There is no point in wasting time
  on such pipe dreams; come back
  to reality. \DM{Medium}
& A tendency to harbor inner grievances
  often cause marital dispute.
  \DHard{Hard} \\


A3
& If you do not work hard, you will
  not earn your daily bread. \DM{Medium}
& There is no use wasting time on
  impossible dreams; come back to
  reality. \DM{Medium}
& The habit of secretly hurting another
  person's feelings often leads to
  conflict between spouses. \DM{Medium} \\

\midrule


\rowcolor{voteswash}
\strut Votes
& \strut\DE{2 easy}, 1 medium
& \strut\DM{3 medium}
& \strut\DHard{2 hard}, 1 medium \\

\bottomrule

\end{tabularx}%
}

\caption{Three annotated entries from the balanced
benchmark. A1-A3 independently supplied English
translations and difficulty judgments. Highlighted
spans indicate idiomatic expressions in context.
Parenthetical English glosses and Romanized span
highlights are provided for illustration only and
are not part of the dataset.}
\label{tab:idiomexamples}

\end{table*}

\endgroup

We introduce \dataset{}, a human-annotated resource for
evaluating figurative meaning preservation and translation
robustness across linguistic representations and
human-perceived difficulty. It comprises
2,023 contextualized idiom entries, each with three
independent human-written English references,
corresponding difficulty judgments and matched input
forms in Standard Bangla, Romanized Bangla and the
Chittagonian dialect. Figure~\ref{fig:methodology}
illustrates the five-stage construction
and evaluation pipeline.

\subsection{Idiom Annotation}
\label{sec:idiom_collection}

\begin{figure}[!h]
    \centering
    \includegraphics[width=\columnwidth]{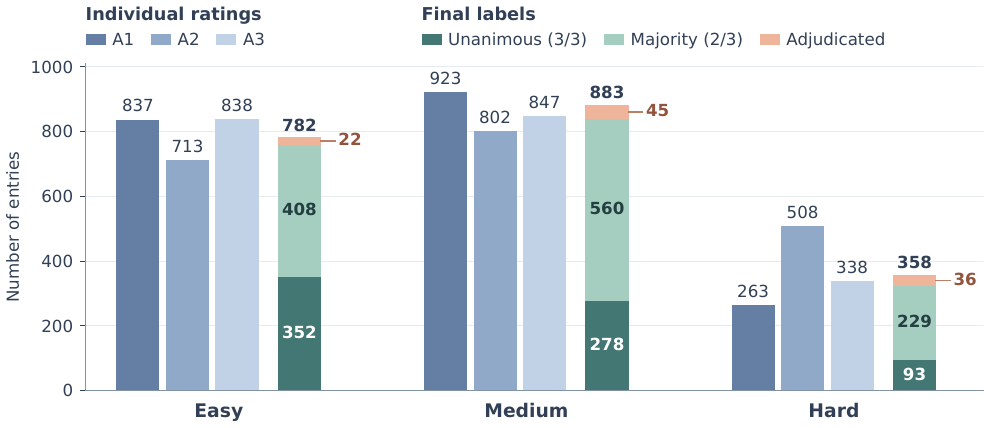}
    \caption{Individual difficulty ratings from A1-A3 and final
    difficulty labels for 2,023 entries. Final-label bars distinguish
    unanimous agreement, two-vote majority and adjudication.}
    \label{fig:difficulty_breakdown}
\end{figure}

Each entry consists of a Bangla idiom, its gloss and a
contextual sentence illustrating its intended usage.
Contextualization captures grammatical and semantic
properties that may not be recoverable from the canonical
idiom alone. For instance, \bng{gtr khaTaena}
(literal meaning: to exert one's body;
figurative meaning: to work hard)
appears as \bng{gtr na khaTael} in
\bng{gtr na khaTael ruiT juTeb na.}
(``If you do not work hard, you will
not earn your daily bread''), introducing negation
 and conditionality that must be preserved in translation. Three annotators (A1-A3) independently
translated each contextual sentence into English and
assigned its perceived translation difficulty
(\textit{Easy}, \textit{Medium} or \textit{Hard}).
Easy idioms are familiar or readily
interpretable; Medium idioms are moderately familiar or
context-dependent; Hard idioms are obscure or culturally
specific and difficult to interpret or translate, even
for native speakers.
This process resulted in 6,069 English
reference translations and 6,069 difficulty judgments,
for a total of \textbf{12,138 human annotations}.
Table~\ref{tab:idiomexamples} illustrates the resulting
annotation structure. The references for \bng{Aakashkusum}
(literal meaning: sky flower;
figurative meaning: an impossible dream),
for example, employ distinct formulations such as
``imagining the impossible,'' ``pipe dreams,'' and
``impossible dreams,'' motivating multi-reference
evaluation of figurative meaning rather than reliance on
a single lexical realization. Final difficulty labels were
assigned by majority vote, with 103 three-way disagreements
(5.1\%) resolved through collaborative adjudication.
Figure~\ref{fig:difficulty_breakdown}
illustrates the individual judgments and their aggregation
into final difficulty labels. Detailed annotation procedures
and agreement analyses are provided in
Appendix~\ref{app:annotation_agreement}.

\subsection{Linguistic Input Variants}
\label{sec:input_variants}

To examine translation robustness across linguistic
representations, we extend each Standard Bangla context
with two additional input forms:

\paragraph{Romanized Bangla.}
Romanized Bangla uses the Latin alphabet
and is common in social media and informal digital
communication. A human annotator Romanized all 2,023
contextual sentences and another verified them, enabling
evaluation beyond conventional Bangla orthography.

\paragraph{Chittagonian Dialect.}
Among Bangla's diverse dialects, Chittagonian
is a linguistically distinct variety spoken primarily in
southeastern Bangladesh.
Dialect variants were generated using BanglaVerse
\citep{sayeedi2026many}
and verified and edited as needed by
a native Chittagonian speaker. Of the 2,023 generated
contexts, 1,479 (73.1\%) required modification, underscoring
the importance of human verification in
dialectal resource construction.

The three input forms share the same contextualized idiom,
English references and difficulty label, enabling
controlled comparisons across linguistic representations.
Idiomatic spans in Standard Bangla and Chittagonian
sentences were manually annotated for
span-marking (SP) prompting.

\subsection{Difficulty-Stratified Benchmark}
\label{sec:benchmark_sampling}

Based on the assigned difficulty labels, \dataset{}
contains 782 Easy, 883 Medium and 358 Hard entries.
To facilitate balanced comparisons across difficulty
levels, we select 500 entries (167 Easy, 167 Medium
and 166 Hard), corresponding to \textbf{1,500 matched
benchmark inputs} across the three linguistic
representations. Further details on corpus construction
and benchmark selection are provided in
Appendix~\ref{app:corpus_construction}.

\subsection{Dataset Characteristics}
\label{sec:lengths}

\begin{figure}[!h]
    \centering
    \includegraphics[width=\columnwidth]{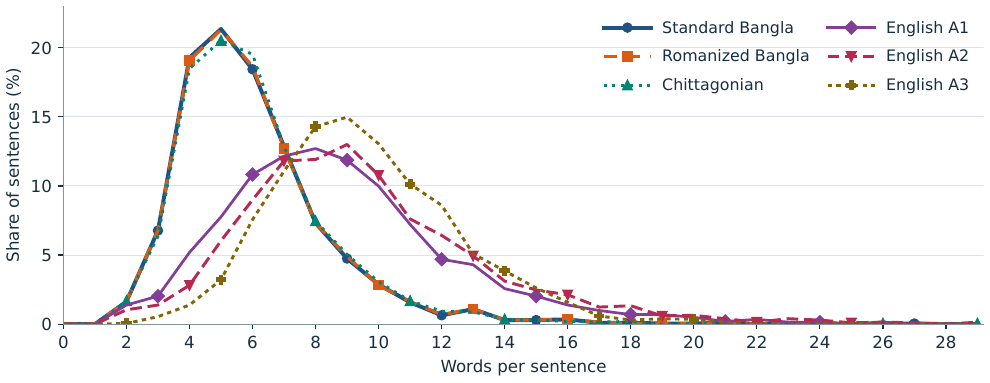}
    \caption{Whitespace-delimited sentence lengths for the three
    input forms and three English references; each series contains
    2,023 sentences.}
    \label{fig:length_distributions}
\end{figure}

Figure~\ref{fig:length_distributions} shows similar
whitespace-delimited sentence-length distributions across
the three input forms, with a median of six words and
means of 6.01, 6.02 and 6.09 for Standard Bangla,
Romanized Bangla and the Chittagonian dialect, respectively.
English references show greater variation, with mean
lengths of 8.83, 9.54 and 9.63 words for A1-A3.
These statistics reflect surface-level variation rather
than comparable linguistic complexity across languages
and scripts. Further corpus diagnostics and reference
diversity analyses appear in
Appendices~\ref{app:corpus_construction}
and~\ref{app:annotation_agreement}, respectively.

\section{Experimental Setup}
\label{sec:experimental_setup}

\subsection{Translation Systems}
\label{sec:translation_systems}

We evaluate ten translation systems across three categories:
six multilingual LLMs (Gemini-3.1-Flash-Lite
\footnote{\url{https://deepmind.google/models/model-cards/gemini-3-1-flash-lite/}},
GPT-6-Luna\footnote{\url{https://openai.com/index/introducing-gpt-6-sol-and-luna/}},
GPT-OSS-20B~\cite{openai2025gptoss120bgptoss20bmodel},
Qwen-3.8-27B\footnote{\url{https://qwen.ai/blog?id=qwen3.8}},
GLM-5.3-Flash~\cite{glm5team2026glm5vibecodingagentic},
and Llama-3.1-8B~\cite{grattafiori2024llama3herdmodels}),
two Bangla-focused LLMs
(TigerLLM-12B~\cite{raihan-zampieri-2025-tigerllm} and
BanglaLlama-8B~\cite{zehady-etal-2026-banglallama}),
and two neural machine translation (NMT) baselines
(IndicTrans2-1B~\cite{gala2023indictrans2highqualityaccessiblemachine} and
NLLB-200-600M~\cite{costa2024scaling}).
LLMs receive strategy-specific prompts,
while NMT baselines translate directly.
Appendix~\ref{app:model_coverage} details model
configurations, decoding hyperparameters and experimental coverage.

\subsection{Prompting Strategies}
\label{sec:prompting_strategies}

All prompting strategies share two instruction settings:
\textit{persona assignment}, positioning the model as a
literary translator specializing in figurative language,
and \textit{anti-literal translation}, encouraging natural
English idiomatic equivalents or meaning-preserving
paraphrases over word-for-word translation. We investigate
eight strategies: \textit{zero-shot} (DZ),
\textit{five-shot} (FS), \textit{cultural context} (CT),
\textit{paraphrase pivot} (PM), \textit{stepwise decomposition}
(SD), \textit{gloss given} (OG), \textit{span marking} (SP)
and \textit{transliteration/normalization} (TT).
The first six apply to all three input forms, with OG
explicitly providing the idiomatic meaning. SP marks
human-annotated idiomatic spans in Standard Bangla and
Chittagonian dialect sentences. TT transliterates Romanized
Bangla or normalizes Chittagonian dialect into Standard
Bangla before translation within a single prompt.
Each LLM is evaluated across 22 input-prompt combinations.
Complete prompt templates and instruction settings appear
in Appendix~\ref{app:prompt_designs}.

\begin{table*}[t]
\centering

\scriptsize
\setlength{\tabcolsep}{2.5pt}
\renewcommand{\arraystretch}{1.10}

\setlength{\aboverulesep}{0pt}
\setlength{\belowrulesep}{0pt}
\setlength{\arrayrulewidth}{0.5pt}
\arrayrulecolor{tblrule}

\resizebox{0.98\textwidth}{!}{
\begin{tabular}{l|*{5}{c}|*{5}{c}|*{5}{c}}

\toprule

\rowcolor{tblblue}
\multicolumn{1}{l|}{}
& \multicolumn{5}{c|}{\textbf{Standard Bangla}}
& \multicolumn{5}{c|}{\textbf{Romanized Bangla}}
& \multicolumn{5}{c}{\textbf{Chittagonian}} \\

\rowcolor{tblblue2}
\multirow{-2}{*}{\textbf{System}}
& BLEU & chrF++ & BERT & CMT & XCMT
& BLEU & chrF++ & BERT & CMT & XCMT
& BLEU & chrF++ & BERT & CMT & XCMT \\

\midrule

\modelicon{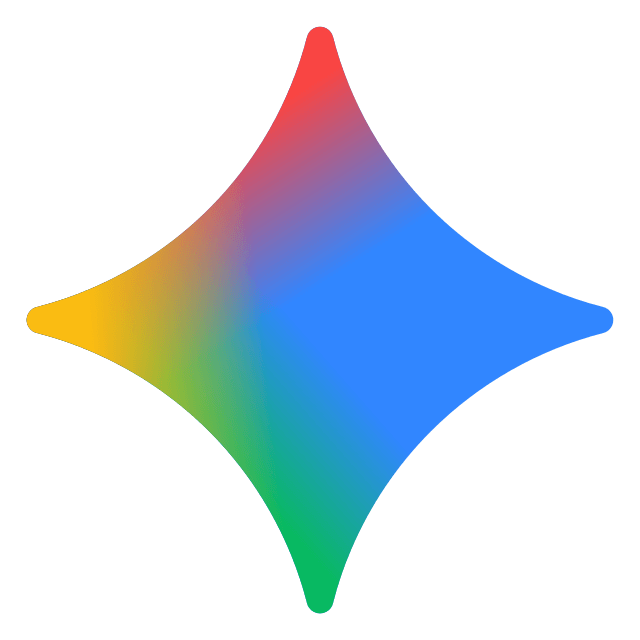}Gemini-3.1-Flash-Lite
& \best{19.16} & 36.57 & 0.910 & 0.726 & 0.715
& \best{17.79} & 35.12 & 0.909 & 0.716 & 0.696
& 14.08 & 31.86 & 0.901 & 0.673 & 0.601 \\

\rowcolor{tblgray}
\modelicon{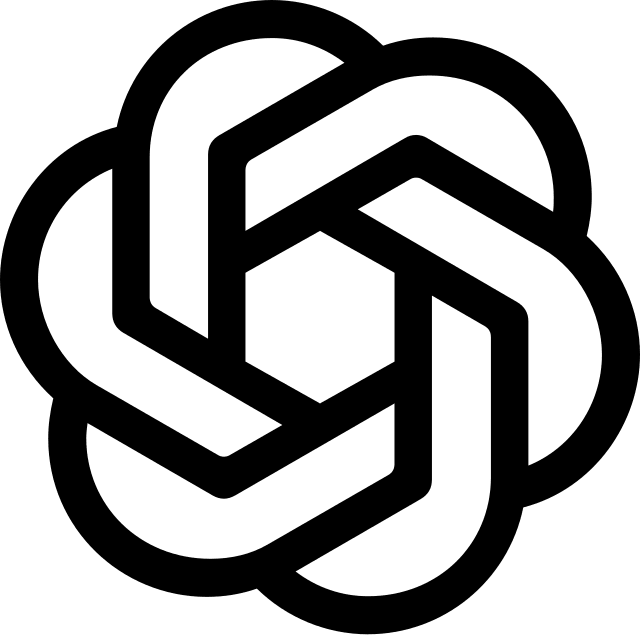}GPT-6-Luna
& 18.74 & \best{38.56} & \best{0.927}
& \best{0.762} & \best{0.811}
& 17.07 & \best{36.54} & \best{0.923}
& \best{0.746} & \best{0.789}
& \best{14.44} & \best{34.23} & \best{0.920}
& \best{0.712} & \best{0.689} \\

\modelicon{openai.png}GPT-OSS-20B
& 12.82 & 31.93 & 0.913 & 0.708 & 0.738
& 6.79 & 23.77 & 0.894 & 0.618 & 0.553
& 7.39 & 24.84 & 0.896 & 0.618 & 0.543 \\

\rowcolor{tblgray}
\modelicon{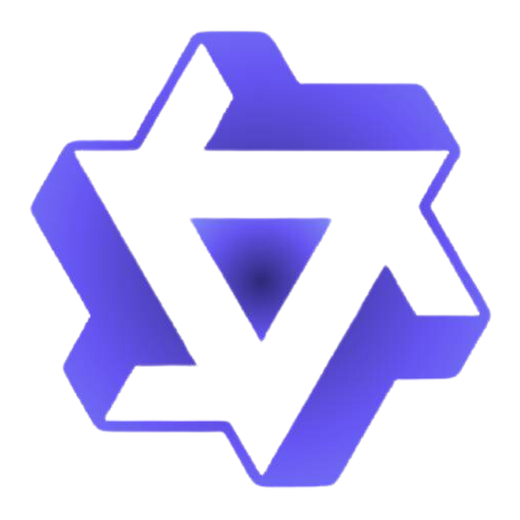}Qwen-3.8-27B
& 15.56 & 35.32 & 0.918 & 0.723 & 0.760
& 8.76 & 25.66 & 0.898 & 0.633 & 0.584
& 9.85 & 28.64 & 0.903 & 0.643 & 0.585 \\

\modelicon{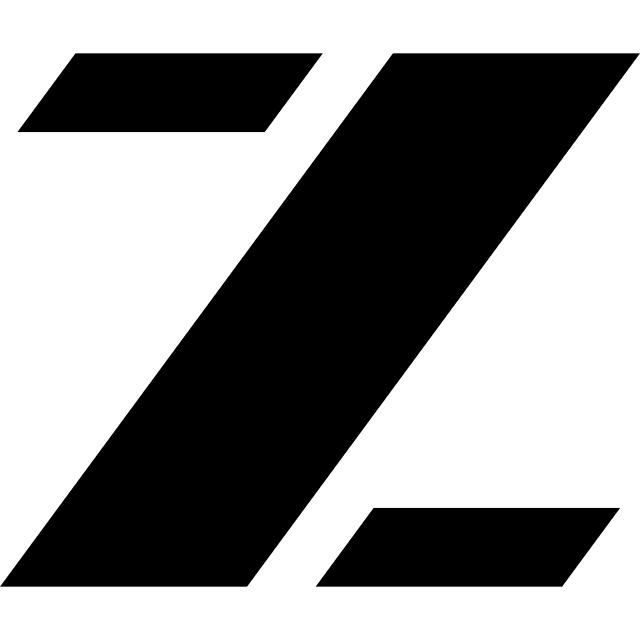}GLM-5.3-Flash
& 12.84 & 33.44 & 0.903 & 0.701 & 0.695
& 9.35 & 29.01 & 0.892 & 0.658 & 0.613
& 7.96 & 27.98 & 0.887 & 0.629 & 0.542 \\

\rowcolor{tblgray}
\modelicon{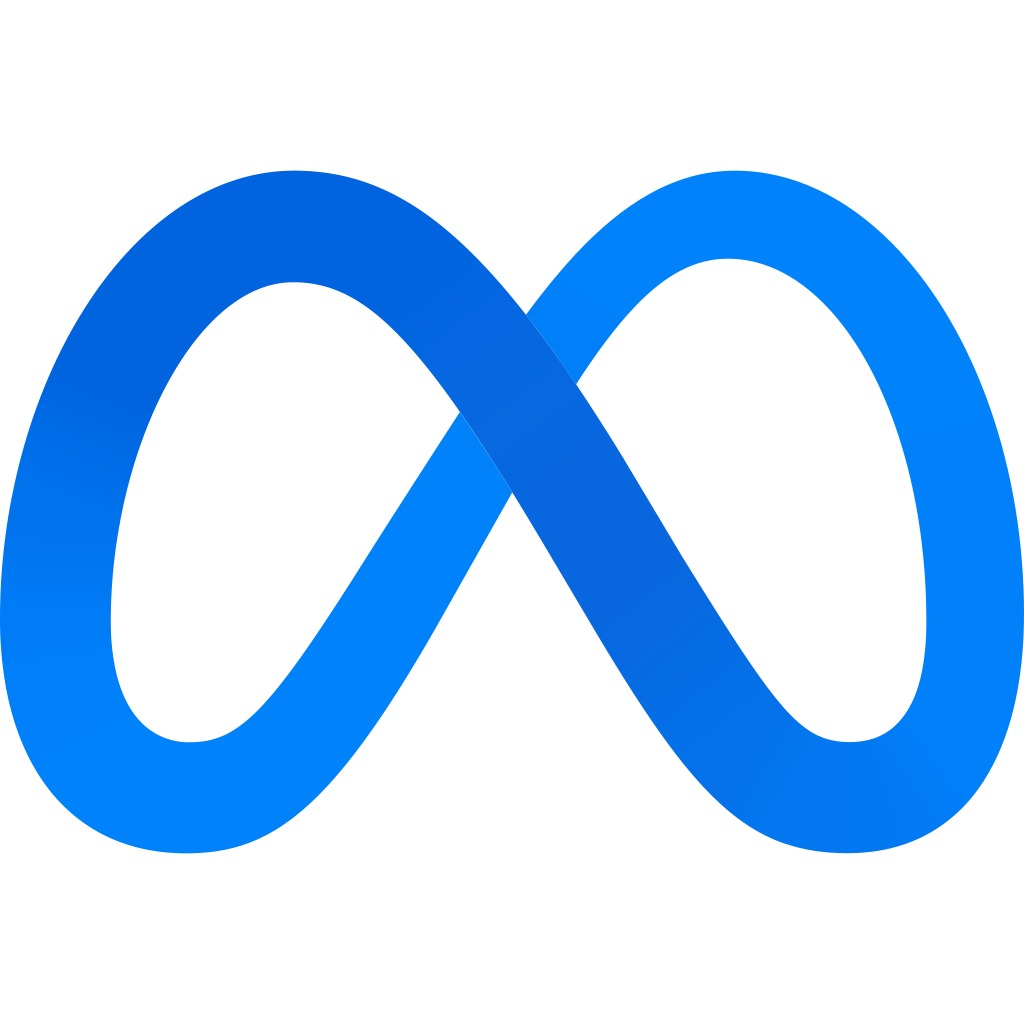}Llama-3.1-8B
& 6.77 & 24.14 & 0.886 & 0.623 & 0.591
& 1.44 & 14.49 & 0.864 & 0.517 & 0.369
& 3.32 & 19.36 & 0.871 & 0.552 & 0.440 \\

\noicon TigerLLM-12B
& 14.50 & 33.48 & 0.914 & 0.712 & 0.754
& 6.40 & 22.66 & 0.890 & 0.606 & 0.560
& 8.13 & 25.87 & 0.894 & 0.621 & 0.554 \\

\rowcolor{tblgray}
\noicon BanglaLlama-8B
& 0.99 & 11.09 & 0.842 & 0.488 & 0.378
& 0.14 & 7.12 & 0.824 & 0.398 & 0.253
& 0.79 & 12.29 & 0.840 & 0.451 & 0.279 \\

\midrule

\rowcolor{tblorange}
\noicon IndicTrans2-1B
& 12.02 & 29.73 & 0.902 & 0.644 & 0.651
& 0.10 & 9.83 & 0.799 & 0.363 & 0.526
& 5.87 & 21.39 & 0.871 & 0.525 & 0.456 \\

\rowcolor{tblorange}
\noicon NLLB-200-600M
& 8.90 & 26.11 & 0.900 & 0.628 & 0.632
& 0.08 & 9.56 & 0.800 & 0.365 & 0.515
& 4.15 & 19.36 & 0.878 & 0.528 & 0.432 \\

\bottomrule
\end{tabular}
}

\caption{Translation performance across ten systems and three
input representations. LLM scores are averaged over available
prompts. Green highlights the best fully evaluated LLM scores;
orange denotes MT baselines. BERT, CMT and XCMT denote
BERTScore F1, COMET and XCOMET.}
\label{tab:model_comparison}
\end{table*}

\subsection{Automatic Evaluation}
\label{sec:automatic_evaluation}

We use thirteen automatic metrics covering three dimensions:
\textbf{Surface-form similarity:}
BLEU~\cite{papineni-etal-2002-bleu},
chrF~\cite{popovic-2015-chrf},
chrF++~\cite{popovic-2017-chrf},
TER~\citep{snover-etal-2006-study},
ROUGE-1/2/L~\cite{lin-2004-rouge},
METEOR~\cite{banerjee-lavie-2005-meteor},
and normalized Levenshtein distance
\citep{yujian2007normalized};
\textbf{Embedding-based semantic similarity:}
BERTScore F1~\cite{zhang2020bertscoreevaluatingtextgeneration}
and LaBSE~\citep{feng-etal-2022-language};
\textbf{Learned translation quality assessment:}
COMET~\cite{rei-etal-2020-comet} and
XCOMET~\cite{guerreiro-etal-2024-xcomet}.
To account for reference variability, we compute each
metric separately against the three human-written English
references and average the scores.
BLEU, chrF, chrF++ and TER are computed at the corpus
level for aggregate comparisons and sentence level for
human-metric alignment. For source-aware metrics, we use
the corresponding Standard Bangla source for Romanized
inputs and the original Chittagonian dialect source.
Additional automatic evaluation analyses appear in
Appendix~\ref{app:automatic_results}.

\subsection{Multidimensional Human Evaluation}
\label{sec:human_evaluation}

To complement automatic evaluation, we conduct a
multidimensional human assessment on a difficulty-stratified
subset of 50 Standard Bangla contexts (17 Easy, 17 Medium
and 16 Hard). We evaluate 500 translations across all ten
systems, using gloss-given prompting for LLMs and direct
translation for NMT baselines. We distinguish dataset annotators (A1-A3),
who produce reference translations and difficulty judgments,
from human reviewers (R1-R3), who independently evaluate
system-generated translations across four dimensions: \textit{figurative adequacy}, \textit{fluency},
\textit{hallucination} and \textit{omission}.
Each dimension uses a three-point ordinal scale (0-2),
with higher scores indicating better figurative adequacy
and fluency but greater severity of hallucination and
omission. In total, we collect \textbf{1,500 independent
human reviews} comprising \textbf{6,000 individual ratings}.
Table~\ref{tab:reviewer_agreement} summarizes inter-reviewer
agreement before aggregation. Figurative adequacy exhibits
the highest ordinal agreement ($\alpha=0.721$), while
hallucination exhibits the lowest ($\alpha=0.309$).
We further assess human-metric alignment using Pearson
and Spearman correlations. Detailed
dimension definitions, scoring guidelines, evaluation
procedures and agreement measures are provided in 
Appendix~\ref{app:human_evaluation}.

\begingroup

\definecolor{raBest}{HTML}{197A78}
\definecolor{raRule}{HTML}{64748B}

\newcommand{\rabest}[1]{%
    \textcolor{raBest}{\textbf{#1}}%
}

\begin{table}[t]
\centering
\scriptsize

\setlength{\tabcolsep}{3pt}
\setlength{\aboverulesep}{0.3pt}
\setlength{\belowrulesep}{0.3pt}
\renewcommand{\arraystretch}{1.08}

\arrayrulecolor{raRule}

\begin{tabular*}{\columnwidth}{
    @{\extracolsep{\fill}}lcccc@{}
}

\toprule

\textbf{Dimension}
& \textbf{Exact Agreement}
& $\boldsymbol{\kappa}$
& \textbf{ICC(A,3)}
& $\boldsymbol{\alpha}$ \\

\midrule

Figurative adequacy
& .715
& \rabest{.547}
& \rabest{.889}
& \rabest{.721} \\

Fluency
& \rabest{.737}
& .458
& .855
& .587 \\

Hallucination
& .675
& .255
& .600
& .309 \\

Omission
& .697
& .500
& .870
& .677 \\

\bottomrule

\end{tabular*}

\caption{Inter-reviewer agreement across four evaluation
dimensions. $\kappa$ and $\alpha$ denote Fleiss' kappa
and ordinal Krippendorff's alpha, respectively.
ICC(A,3) measures average-measures absolute agreement.}
\label{tab:reviewer_agreement}

\end{table}
\endgroup

\section{Results}
\label{sec:results}

\subsection{Quantitative Results}
\label{sec:quantitative_results}

Table~\ref{tab:model_comparison} presents translation
performance across the three input representations.
GPT-6-Luna achieves the highest BERTScore F1, COMET,
and XCOMET scores across all three representations,
whereas Gemini-3.1-Flash-Lite leads in BLEU for
Standard and Romanized Bangla. Notably, BanglaLlama-8B exhibits substantial generation
failures, with only 5,975 of 11,000 expected outputs
available (54.3\%). The scores are therefore conditional
on output availability and subsequent aggregate
comparisons are restricted to the seven LLMs with
complete coverage. Further analyses of translation performance and
prompt effectiveness are provided in
Appendix~\ref{app:automatic_results}.

\phantomsection
\label{sec:difficulty_results}
\noindent\textbf{Difficulty and Linguistic Variation.}
As shown in Table~\ref{tab:difficulty_combined},
translation performance consistently declines with
increasing human-perceived difficulty across all three
linguistic representations. Across seven fully evaluated
LLMs and six shared prompting strategies, the Easy--Hard
COMET gaps are 0.080, 0.073 and 0.072 for Standard
Bangla, Romanized Bangla and the Chittagonian dialect,
respectively. Human evaluation also reveals
lower figurative adequacy and fluency, but
higher hallucination and omission, for Hard idioms.
Difficulty-related degradation persists
even with gloss-given prompting (OG), with corresponding
COMET gaps of 0.079, 0.084 and 0.078, indicating that
explicit semantic guidance does not eliminate the
challenges of harder idioms.

\begin{table*}[t]
\centering

\scriptsize
\setlength{\tabcolsep}{2.5pt}
\renewcommand{\arraystretch}{1.10}

\setlength{\aboverulesep}{0pt}
\setlength{\belowrulesep}{0pt}
\setlength{\arrayrulewidth}{0.5pt}
\arrayrulecolor{tblrule}

\resizebox{0.98\textwidth}{!}{
\begin{tabular}{l|*{5}{c}|*{5}{c}|*{5}{c}}

\toprule

\rowcolor{tblblue}
\multicolumn{1}{l|}{}
& \multicolumn{5}{c|}{\textbf{Standard Bangla}}
& \multicolumn{5}{c|}{\textbf{Romanized Bangla}}
& \multicolumn{5}{c}{\textbf{Chittagonian}} \\

\rowcolor{tblblue2}
\multirow{-2}{*}{\textbf{Strategy}}
& BLEU & chrF++ & BERT & CMT & XCMT
& BLEU & chrF++ & BERT & CMT & XCMT
& BLEU & chrF++ & BERT & CMT & XCMT \\

\midrule

Zero-shot (DZ)
& 7.69 & 26.15 & 0.872 & 0.640 & 0.562
& 5.21 & 20.96 & 0.862 & 0.583 & 0.448
& 4.77 & 21.34 & 0.858 & 0.578 & 0.431 \\

\rowcolor{tblgray}
Five-shot (FS)
& 18.11 & 37.09 & 0.922 & 0.729 & 0.772
& 12.90 & 30.28 & 0.907 & 0.661 & 0.636
& \best{12.43} & 30.89 & 0.909 & 0.659 & 0.611 \\

Cultural (CT)
& 14.59 & 34.00 & 0.915 & 0.704 & 0.741
& 9.42 & 27.03 & 0.900 & 0.638 & 0.608
& 9.11 & 28.09 & 0.900 & 0.627 & 0.571 \\

\rowcolor{tblgray}
Paraphrase (PM)
& 12.14 & 31.39 & 0.912 & 0.705 & 0.732
& 7.04 & 24.18 & 0.894 & 0.625 & 0.569
& 8.18 & 26.07 & 0.899 & 0.627 & 0.562 \\

Stepwise (SD)
& 15.09 & 33.32 & 0.915 & 0.718 & 0.741
& 9.79 & 26.19 & 0.899 & 0.644 & 0.608
& 9.13 & 27.16 & 0.899 & 0.642 & 0.575 \\

\rowcolor{tblgray}
Gloss given (OG)
& \best{18.43} & \best{38.14}
& \best{0.925} & \best{0.752} & \best{0.792}
& 13.58 & 31.85
& \best{0.913} & \best{0.702} & \best{0.701}
& 12.24 & \best{31.69}
& \best{0.912} & \best{0.679} & \best{0.639} \\

Span marking (SP)
& 15.91 & 35.22 & 0.914 & 0.701 & 0.736
& \na & \na & \na & \na & \na
& 10.27 & 28.63 & 0.902 & 0.628 & 0.571 \\

\rowcolor{tblgray}
Translit./Norm. (TT)
& \na & \na & \na & \na & \na
& \best{13.77} & \best{32.77}
& 0.910 & 0.678 & 0.677
& 12.22 & 31.65 & 0.906 & 0.651 & 0.595 \\

\bottomrule
\end{tabular}
}

\caption{Prompting performance across three inputs,
averaged over seven fully evaluated LLMs. Green highlights
best scores; dashes denote non-applicable conditions. TT denotes
transliteration or normalization.}
\label{tab:prompt_comparison}
\end{table*}

\begingroup

\definecolor{dvHeader}{HTML}{E5DFF1}
\definecolor{dvGroup}{HTML}{EDE8F5}
\definecolor{dvPurple}{HTML}{493761}

\definecolor{dvEasy}{HTML}{F1F6EF}
\definecolor{dvMedium}{HTML}{FFFCF4}
\definecolor{dvHard}{HTML}{FCEDF0}

\definecolor{dvEasyInk}{HTML}{416448}
\definecolor{dvMediumInk}{HTML}{85652E}
\definecolor{dvHardInk}{HTML}{9A4557}
\definecolor{dvChange}{HTML}{A24B60}
\definecolor{dvRule}{HTML}{B7ADC8}

\begin{table}[!h]
\centering
\scriptsize

\setlength{\fboxsep}{0.4pt}
\setlength{\tabcolsep}{1.2pt}
\setlength{\aboverulesep}{0.1pt}
\setlength{\belowrulesep}{0.1pt}
\setlength{\abovecaptionskip}{3pt}
\setlength{\extrarowheight}{0pt}
\renewcommand{\arraystretch}{0.98}

\arrayrulecolor{dvRule}

\newcommand{\dvcell}[2]{%
    \makebox[0.52\linewidth][r]{#1}%
    \makebox[0.48\linewidth][l]{%
        \kern0.4pt
        \raisebox{-0.4ex}{%
            \fontsize{5}{5}\selectfont
            \color{dvChange}#2}}%
}

\newcommand{\dvbest}[1]{%
    \dvcell{\textbf{#1}}{}%
}

\newcommand{\dvgroup}[1]{%
    \rowcolor{dvGroup}
    \multicolumn{6}{@{}l@{}}{%
        \strut\ \textcolor{dvPurple}{\textit{#1}}%
    }\\
}

\newcommand{\dvE}{%
    \rowcolor{dvEasy}
    \textcolor{dvEasyInk}{Easy}%
}

\newcommand{\dvM}{%
    \rowcolor{dvMedium}
    \textcolor{dvMediumInk}{Medium}%
}

\newcommand{\dvH}{%
    \rowcolor{dvHard}
    \textcolor{dvHardInk}{Hard}%
}

\newcommand{\dvhead}[1]{%
    \makebox[\linewidth][c]{%
        \fontsize{6}{6}\selectfont
        \color{dvPurple}\bfseries #1%
    }%
}


\begin{tabularx}{\columnwidth}{
    @{}
    p{0.15\columnwidth}
    *{5}{>{\centering\arraybackslash}X}
    @{}
}

\toprule

\rowcolor{dvHeader}
\multicolumn{6}{@{}l@{}}{%
    \strut\ \textcolor{dvPurple}{%
    \textbf{A. Automatic evaluation} (500 contexts)}
}\\

\midrule

\textcolor{dvPurple}{\textbf{Level}}
& \textcolor{dvPurple}{\textbf{BLEU}}
& \textcolor{dvPurple}{\textbf{chrF++}}
& \textcolor{dvPurple}{\textbf{BERT}}
& \textcolor{dvPurple}{\textbf{CMT}}
& \textcolor{dvPurple}{\textbf{XCMT}}\\


\dvgroup{Standard Bangla}

\dvE
& \dvbest{17.65}
& \dvbest{37.14}
& \dvbest{.919}
& \dvbest{.746}
& \dvbest{.784}\\

\dvM
& \dvcell{14.92}{-15.5\%}
& \dvcell{34.08}{-8.2\%}
& \dvcell{.911}{-0.9\%}
& \dvcell{.711}{-4.7\%}
& \dvcell{.726}{-7.4\%}\\

\dvH
& \dvcell{10.89}{-38.3\%}
& \dvcell{29.54}{-20.5\%}
& \dvcell{.901}{-1.9\%}
& \dvcell{.666}{-10.7\%}
& \dvcell{.659}{-16.0\%}\\


\dvgroup{Romanized Bangla}

\dvE
& \dvbest{12.45}
& \dvbest{29.82}
& \dvbest{.903}
& \dvbest{.675}
& \dvbest{.659}\\

\dvM
& \dvcell{10.19}{-18.2\%}
& \dvcell{27.79}{-6.8\%}
& \dvcell{.896}{-0.8\%}
& \dvcell{.649}{-3.8\%}
& \dvcell{.595}{-9.8\%}\\

\dvH
& \dvcell{6.69}{-46.3\%}
& \dvcell{23.18}{-22.3\%}
& \dvcell{.887}{-1.7\%}
& \dvcell{.602}{-10.8\%}
& \dvcell{.531}{-19.4\%}\\


\dvgroup{Chittagonian dialect}

\dvE
& \dvbest{11.62}
& \dvbest{30.63}
& \dvbest{.905}
& \dvbest{.674}
& \dvbest{.640}\\

\dvM
& \dvcell{9.45}{-18.7\%}
& \dvcell{27.83}{-9.1\%}
& \dvcell{.895}{-1.2\%}
& \dvcell{.629}{-6.7\%}
& \dvcell{.542}{-15.3\%}\\

\dvH
& \dvcell{7.18}{-38.2\%}
& \dvcell{24.77}{-19.1\%}
& \dvcell{.888}{-1.9\%}
& \dvcell{.602}{-10.7\%}
& \dvcell{.512}{-20.0\%}\\

\bottomrule
\end{tabularx}

\par\vspace{1pt}


\begin{tabularx}{\columnwidth}{
    @{}
    p{0.15\columnwidth}
    >{\hsize=1.40\hsize\linewidth=\hsize
      \centering\arraybackslash}X
    >{\hsize=0.75\hsize\linewidth=\hsize
      \centering\arraybackslash}X
    >{\hsize=1.05\hsize\linewidth=\hsize
      \centering\arraybackslash}X
    >{\hsize=0.80\hsize\linewidth=\hsize
      \centering\arraybackslash}X
    @{}
}

\rowcolor{dvHeader}
\multicolumn{5}{@{}l@{}}{%
    \strut\ \textcolor{dvPurple}{%
    \textbf{B. Human evaluation} (50 contexts)}
}\\

\midrule

{\fontsize{6}{6}\selectfont
 \color{dvPurple}\textbf{Level}}
& \dvhead{Figurative adequacy $\uparrow$}
& \dvhead{Fluency $\uparrow$}
& \dvhead{Hallucination $\downarrow$}
& \dvhead{Omission $\downarrow$}\\[-0.5pt]

\dvE
& \dvbest{1.247}
& \dvbest{1.573}
& \dvbest{0.378}
& \dvbest{0.665}\\

\dvM
& \dvcell{1.245}{-0.2\%}
& \dvcell{1.553}{-1.2\%}
& \dvcell{0.388}{+2.6\%}
& \dvcell{0.676}{+1.8\%}\\

\dvH
& \dvcell{1.121}{-10.1\%}
& \dvcell{1.460}{-7.1\%}
& \dvcell{0.477}{+26.1\%}
& \dvcell{0.831}{+25.1\%}\\

\bottomrule
\end{tabularx}

\caption{Difficulty-wise automatic and human evaluation.
Subscripts indicate relative changes (\%) from Easy,
computed before rounding.}
\label{tab:difficulty_combined}

\end{table}
\endgroup

\finding{1}{Human-perceived difficulty remains associated
with translation degradation across linguistic
representations, even under explicit semantic guidance.}

\phantomsection
\label{sec:prompt_results}
\noindent\textbf{Prompt Effectiveness.} As shown in Table~\ref{tab:prompt_comparison},
gloss-given prompting achieves the highest mean
COMET scores for Standard Bangla (0.752),
Romanized Bangla (0.702) and the Chittagonian
dialect (0.679). Relative to five-shot prompting,
the corresponding improvements are 0.023, 0.041,
and 0.019. However, prompt effectiveness depends on both input
representation and the evaluation criterion.
For Romanized Bangla, transliteration prompting (TT)
outperforms OG in BLEU and chrF++, despite obtaining
a lower COMET score (0.678 versus 0.702).
The preferred strategy can therefore change depending
on whether evaluation emphasizes surface similarity
or learned translation quality. Prompting gains also vary 
descriptively across difficulty
levels. For example, in the Chittagonian dialect, OG
improves COMET over zero-shot prompting by approximately
0.114 for Easy items, compared with 0.085 for Hard
items. 

\finding{2}{Prompting effectiveness varies with
linguistic representation, difficulty and evaluation
criterion, rather than exhibiting a universally
optimal strategy.}

\begin{figure}[t]
    \centering
    \includegraphics[width=\columnwidth]
    {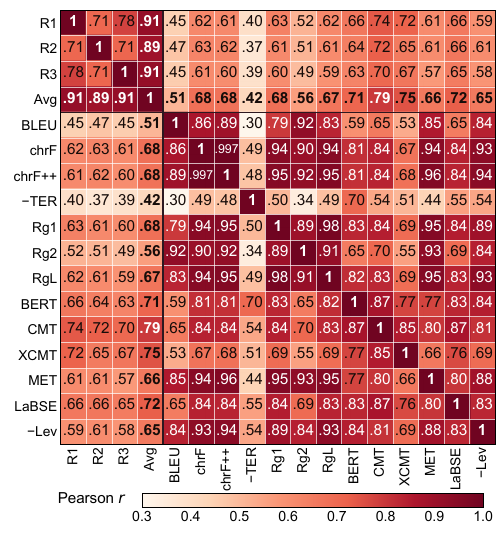}
    \caption{Pearson correlations among
    individual (R1-R3) and mean figurative adequacy
    scores and thirteen automatic metrics.
    TER and normalized Levenshtein distance are
    sign-reversed to align score directions.}
    \label{fig:reviewer_pearson}
\end{figure}

\phantomsection
\label{sec:qualitative_prompts_quant}
\noindent\textbf{Fluency and Metric Reliability.} 
Human evaluation reveals a discrepancy between fluency
and figurative adequacy. Among the 366 translations
receiving the maximum median fluency score, 116
(31.7\%) receive a lower median figurative adequacy
score, including 27 outputs with a score of zero.
This demonstrates that natural-sounding translations
can conceal substantial loss of idiomatic meaning. Figure~\ref{fig:reviewer_pearson} compares individual
and aggregated human judgments with thirteen automatic
metrics. COMET achieves Pearson correlations of 0.736,
0.722 and 0.701 with individual figurative adequacy
ratings (R1-R3) and 0.795 with their mean score. Semantic and learned metrics generally exhibit
stronger associations with human judgments than
lexical-overlap metrics. Nevertheless, stronger correlation does not guarantee correct translation preferences. Among 1,778
within-context system pairs with unequal mean human
adequacy scores, COMET reverses human preferences
in 190 cases (10.7\%), compared with 351 (19.7\%)
for BLEU. Detailed human evaluation and metric
alignment analyses are provided in
Appendix~\ref{app:human_evaluation}.

\finding{3}{Semantic and learned metrics generally
align more closely with human judgments than lexical
metrics, but neither fluency nor automatic evaluation
guarantees figurative meaning preservation.}

\subsection{Qualitative Results}
\label{sec:qualitative_results}

We examine translations of a shared
contextualized idiom to illustrate the effects of prompting
strategies and linguistic representations on figurative
meaning preservation, as reflected in automatic and
human evaluation.

\phantomsection
\label{sec:qualitative_prompts}
\noindent\textbf{Prompt-Induced Semantic Shifts.}
Table~\ref{tab:idiom-case} illustrates substantial
semantic variation across prompts and input
representations. Under zero-shot prompting, Qwen-3.8-27B
misinterprets physical effort as physical build in Standard
Bangla and introduces an irrelevant reference
to a rat's hole in Romanized Bangla, while preserving the
intended meaning in the Chittagonian dialect.
Gloss guidance resolves both errors,
raising XCOMET from 0.678 to 0.928 for Standard Bangla
and 0.592 to 0.928 for Romanized Bangla. Conversely,
Chittagonian zero-shot translation outperforms its
gloss-guided counterpart on XCOMET (0.913 vs.\ 0.833),
although both preserve the intended relationship between
effort and livelihood.

\begingroup

\definecolor{qHeader}{RGB}{227,239,242}
\definecolor{qStub}{RGB}{239,244,248}
\definecolor{qStripe}{RGB}{249,251,252}
\definecolor{qKeep}{RGB}{188,232,210}
\definecolor{qShift}{RGB}{255,228,163}
\definecolor{qWrong}{RGB}{248,205,210}
\definecolor{qGray}{RGB}{93,105,113}
\definecolor{qRule}{RGB}{180,199,205}

\newcommand{\QK}[1]{{%
  \sethlcolor{qKeep}\bfseries\hl{#1}}}
\newcommand{\QS}[1]{{%
  \sethlcolor{qShift}\bfseries\hl{#1}}}
\newcommand{\QW}[1]{{%
  \sethlcolor{qWrong}\bfseries\hl{#1}}}

\newcommand{\QSc}[1]{{%
  \color{qGray}%
  \fontsize{5}{5.5}\selectfont
  \mbox{#1}}}

\newcommand{\QNA}{{\color{qGray}\itshape ---}}

\font\qBang=bang10 scaled 650
\renewcommand{\bng}[1]{{\qBang #1}}

\begin{table}[htbp]
\centering

\fontsize{6.2}{6.8}\selectfont
\setlength{\tabcolsep}{2pt}
\renewcommand{\arraystretch}{0.93}
\arrayrulecolor{qRule}

\begin{tabularx}{\columnwidth}{@{}
>{\columncolor{qStub}\bfseries
  \raggedright\arraybackslash}p{18pt}
*{3}{>{\raggedright\arraybackslash}X}
@{}}

\toprule

\rowcolor{qHeader}
\multicolumn{4}{c}{
  \textbf{Idiom:} \bng{gtr khaTaena}
  (to exert one's body)
} \\

\rowcolor{qHeader}
\multicolumn{4}{c}{
  \textbf{Meaning:} \bng{pirshRm kra}
  (to work hard)
} \\

\rowcolor{qHeader}
St.
& \textbf{Bengali}
& \textbf{Romanized}
& \textbf{Chittagonian Dialect} \\

\midrule

Ctx.
& \bng{gtr na khaTael ruiT juTeb na}
& Gotor na khatale ruti jutbe na.
& \bng{gtr n khaTa{I}el
  ruiT ju{I}Teta nJ.} \\

\midrule

Refs
& \multicolumn{3}{
  >{\raggedright\arraybackslash}
  p{\dimexpr\columnwidth-18pt-2\tabcolsep\relax}}{
  \textbf{A1} If you don't work hard,
  you won't get any bread.

  \textbf{A2} You won't get your daily
  bread unless you put in some physical labor.

  \textbf{A3} If you do not work hard,
  you will not earn your daily bread.
} \\

\midrule

DZ
& You won't get a crust of bread without
  \QW{a strong build}. \QSc{0.470/0.678}
& You can't get bread out of
  \QW{a rat's hole}. \QSc{0.466/0.592}
& You can't get bread without
  \QK{putting in the work}. \QSc{0.719/0.913} \\

\rowcolor{qStripe}
FS
& You won't get bread without
  \QK{working hard}. \QSc{0.801/0.945}
& The bread won't fit in the
  \QW{pocket}. \QSc{0.497/0.490}
& You can't get bread without
  \QK{working}. \QSc{0.729/0.888} \\

CT
& You won't get a crust of bread unless
  you \QK{put in the work}.
  \QSc{0.653/0.844}
& You can't make a meal out of
  \QW{a few crumbs}. \QSc{0.485/0.578}
& You can't get bread without
  \QK{putting in the work}.
  \QSc{0.713/0.913} \\

\rowcolor{qStripe}
SP
& You won't get bread by
  \QW{pulling the ceiling}.
  \QSc{0.535/0.569}
& \QNA
& You can't make a meal out of
  \QW{a crust}. \QSc{0.430/0.427} \\

PM
& I have \QW{no connections},
  so even if I try, I won't get
  a loaf of bread. \QSc{0.602/0.621}
& Don't \QW{eat that bread}.
  \QSc{0.498/0.493}
& If you don't \QK{put in the work},
  you won't get a bite to eat.
  \QSc{0.658/0.828} \\

\rowcolor{qStripe}
SD
& If you are \QW{weak},
  you won't find any food.
  \QSc{0.584/0.630}
& You can't expect to be
  \QW{treated like family}
  if you're not one.
  \QSc{0.476/0.491}
& You don't get \QS{anything}
  without putting in the work.
  \QSc{0.630/0.844} \\

OG
& You can't get bread without
  \QK{putting in the work}.
  \QSc{0.725/0.928}
  {\color{qGray}\bfseries R1-R3: 2,2,2}
& You can't get bread without
  \QK{putting in the work}.
  \QSc{0.725/0.928}
& You can't make ends meet without
  putting in the work.
  \QSc{0.654/0.833} \\

\rowcolor{qStripe}
TT
& \QNA
& You won't get bread
  \QW{without a loaf}.
  \QSc{0.567/0.721}
& \QS{If I hadn't worked hard},
  I wouldn't have been able to
  afford bread. \QSc{0.664/0.875} \\

\bottomrule
\end{tabularx}

\par\vspace{1pt}
{\raggedright
\fontsize{5.5}{6}\selectfont
\QK{Retained}\ \textbar\
\QS{Shifted detail}\ \textbar\
\QW{Changed meaning}.
Scores: COMET/XCOMET.
DZ: zero-shot; FS: five-shot; CT: cultural;
SP: span marked; PM: paraphrase pivot;
SD: stepwise; OG: gloss given;
TT: transliteration/normalization.
--: outside design.
Human ratings (0-2) for Bengali OG only.
\par}

\caption{Qualitative comparison of idiom translation
across input variants and prompting strategies.}
\label{tab:idiom-case}

\end{table}
\endgroup

\finding{4}{Explicit idiomatic guidance can resolve
semantic misinterpretations without necessarily improving
automatic scores across all input representations.}

\phantomsection
\label{sec:qualitative_metrics}
\noindent\textbf{Lexical Overlap and Figurative Adequacy.}
Table~\ref{tab:qualitative_human_comparison} illustrates discrepancies
between lexical similarity and figurative adequacy.
IndicTrans2-1B and NLLB-200-600M achieve comparatively
high BLEU scores (24.73 and 16.85), despite receiving
unanimous zero ratings for meaning preservation.
Both translations retain the word ``bread'' but
incorrectly replace working with eating. Conversely, Qwen-3.8-27B, TigerLLM-12B and GPT-OSS-20B receive unanimous maximum meaning scores without
hallucination or omission, despite considerably lower
BLEU scores. COMET and XCOMET rank these translations
above both NMT outputs, aligning with human preferences.
Gemini-3.1-Flash-Lite's rendering, ``No pain, no gain,''
receives mixed meaning judgments, reflecting ambiguity
in evaluating semantically related but less contextually
specific translations. Additional qualitative examples are presented in
Appendix~\ref{app:qualitative_examples}.

\begingroup

\definecolor{hHeader}{HTML}{DFEEF0}
\definecolor{hStripe}{HTML}{F5F8FA}
\definecolor{hGreen}{HTML}{D5EFDF}
\definecolor{hAmber}{HTML}{FFF0CE}
\definecolor{hRed}{HTML}{F9DCE0}
\definecolor{hRule}{HTML}{B2C5CB}

\newcommand{\HG}[1]{{\sethlcolor{hGreen}\hl{#1}}}
\newcommand{\HA}[1]{{\sethlcolor{hAmber}\hl{#1}}}
\newcommand{\HR}[1]{{\sethlcolor{hRed}\hl{#1}}}

\newcommand{\SG}[1]{{%
  \setlength{\fboxsep}{0.35pt}%
  \colorbox{hGreen}{#1}}}

\newcommand{\SA}[1]{{%
  \setlength{\fboxsep}{0.35pt}%
  \colorbox{hAmber}{#1}}}

\newcommand{\SR}[1]{{%
  \setlength{\fboxsep}{0.35pt}%
  \colorbox{hRed}{#1}}}

\newcommand{\HRatings}[4]{%
  {\renewcommand{\arraystretch}{0.92}%
  \begin{tabular}[t]{@{}l@{\hspace{1.5pt}}l@{}}
    \textbf{M}$\uparrow$\,#1 &
    \textbf{F}$\uparrow$\,#2 \\
    \textbf{H}$\downarrow$\,#3 &
    \textbf{O}$\downarrow$\,#4
  \end{tabular}}%
}

\newcommand{\HMetrics}[3]{%
  {\renewcommand{\arraystretch}{0.90}%
  \begin{tabular}[t]{@{}l@{\hspace{1.5pt}}r@{}}
    BLEU$\uparrow$ & #1 \\
    CMT$\uparrow$  & #2 \\
    XCMT$\uparrow$ & #3
  \end{tabular}}%
}

\newcommand{\HSystem}[2]{%
  \textbf{#1}\par
  #2%
}

\font\hBang=bang10 scaled 700
\renewcommand{\bng}[1]{{\hBang #1}}

\begin{table}[!h]
\centering

\fontsize{6.8}{7.6}\selectfont
\setlength{\tabcolsep}{1.5pt}
\renewcommand{\arraystretch}{0.94}
\setlength{\extrarowheight}{0pt}
\setlength{\parskip}{0pt}

\setlength{\aboverulesep}{0pt}
\setlength{\belowrulesep}{0pt}
\setlength{\arrayrulewidth}{0.4pt}
\setlength{\abovecaptionskip}{3pt}
\arrayrulecolor{hRule}

\begin{tabularx}{\columnwidth}{@{}
>{\centering\arraybackslash}X
|
>{\centering\arraybackslash}X
|
>{\centering\arraybackslash}X
@{}}

\toprule

\rowcolor{hHeader}
\multicolumn{3}{c}{
  \textbf{Idiom:} \bng{gtr khaTaena}
  (to exert one's body)
} \\

\rowcolor{hHeader}
\multicolumn{3}{c}{
  \textbf{Meaning:} \bng{pirshRm kra}
  (to work hard)
} \\

\midrule

\rowcolor{hStripe}
\textbf{Bengali}
& \textbf{Romanized}
& \textbf{Chittagonian} \\

\bng{gtr na khaTael ruiT juTeb na}
& Gotor na khatale ruti jutbe na.
& \bng{gtr n khaTa{I}el ruiT ju{I}Teta nJ.} \\

\bottomrule
\end{tabularx}

\vspace{1pt}

\begin{tabularx}{\columnwidth}{@{}
>{\raggedright\arraybackslash}X
|
c
|
l
@{}}

\toprule

\rowcolor{hHeader}
\textbf{System / Translation}
& \textbf{Human ratings}
& \textbf{Automatic} \\

\midrule

\HSystem{Qwen-3.8-27B}{
  You can't get bread without
  \HG{putting in the work}.
}
&
\HRatings
  {\SG{2/2/2}}
  {\SG{2/2/2}}
  {\SG{0/0/0}}
  {\SG{0/0/0}}
&
\HMetrics
  {4.14}
  {0.725}
  {0.928}
\\[0.5pt]

\rowcolor{hStripe}
\HSystem{TigerLLM-12B}{
  You won't get bread without
  \HG{working hard}.
}
&
\HRatings
  {\SG{2/2/2}}
  {\SA{2/1/2}}
  {\SG{0/0/0}}
  {\SG{0/0/0}}
&
\HMetrics
  {7.50}
  {\textbf{0.801}}
  {\textbf{0.945}}
\\[0.5pt]

\HSystem{GPT-OSS-20B}{
  If you don't \HG{put in the effort},
  you won't earn a living.
}
&
\HRatings
  {\SG{2/2/2}}
  {\SG{2/2/2}}
  {\SG{0/0/0}}
  {\SG{0/0/0}}
&
\HMetrics
  {7.84}
  {0.717}
  {0.924}
\\[0.5pt]

\rowcolor{hStripe}
\HSystem{Gemini-3.1-Flash-Lite}{
  \HA{No pain, no gain}.
}
&
\HRatings
  {\SA{2/1/1}}
  {\SA{2/2/1}}
  {\SA{0/0/1}}
  {\SA{0/0/1}}
&
\HMetrics
  {2.61}
  {0.446}
  {0.404}
\\[0.5pt]

\midrule

\HSystem{IndicTrans2-1B}{
  If you \HR{don't eat last time},
  you won't get any bread.
}
&
\HRatings
  {\SR{0/0/0}}
  {\SA{1/1/0}}
  {\SR{2/0/2}}
  {\SR{2/2/2}}
&
\HMetrics
  {\SA{\textbf{24.73}}}
  {0.576}
  {0.753}
\\[0.5pt]

\rowcolor{hStripe}
\HSystem{NLLB-200-600M}{
  If you \HR{don't eat},
  you won't get bread.
}
&
\HRatings
  {\SR{0/0/0}}
  {\SA{2/1/0}}
  {\SR{2/0/2}}
  {\SR{2/2/2}}
&
\HMetrics
  {\SA{16.85}}
  {0.642}
  {0.728}
\\

\bottomrule
\end{tabularx}

\caption{Human and automatic evaluation of Bengali idiom
translations. LLMs use OG; NMT translates directly.
Ratings: R1-R3. M: meaning, F: fluency,
H: hallucination, O: omission.
$\uparrow$/$\downarrow$: higher/lower is better.
Highlights: \HG{preserved}, \HA{partial},
or \HR{changed} meaning.}
\label{tab:qualitative_human_comparison}

\end{table}
\endgroup

\finding{5}{Lexical overlap can conceal figurative meaning
loss, while semantically faithful translations may receive
comparatively low lexical scores.}



\section{Conclusion}
\label{sec:conclusion}

We introduced \dataset{} (Bangla Idiom Translation Corpus), a human-centered,
difficulty-stratified benchmark for Bangla-to-English
idiom translation, integrating multiple human-written
references, perceived difficulty judgments and matched
Standard Bangla, Romanized Bangla and Chittagonian
dialect representations. Through extensive automatic
and multidimensional human evaluation, we investigated
the relationship between idiom difficulty, linguistic
variation, prompting effectiveness and figurative
meaning preservation. Our findings reveal
that human-perceived difficulty remains associated with
translation degradation even with explicit idiomatic knowledge,
while prompting effectiveness depends on linguistic
representation, difficulty and evaluation criteria.
Although semantic and learned metrics generally align
more closely with human judgments, neither high automatic
scores nor linguistic fluency guarantees figurative meaning
preservation, underscoring the importance of human-grounded
evaluation in figurative language translation.
We hope that \dataset{} will facilitate future research
on linguistically robust and semantically faithful
translation, particularly in under-resourced languages.

\clearpage
\newpage

\section*{Limitations}
\label{sec:limitations}

\noindent\textit{Linguistic Coverage.}
Although \dataset{} incorporates three linguistic
representations, it covers only one regional dialect,
leaving other Bangla dialects and orthographic
variations unexplored.

\noindent\textit {Benchmark Size.}
Although the corpus comprises 2,023
contextualized idiom entries, translation experiments
are limited to 500 difficulty-balanced examples.
Evaluating the entire corpus could provide broader
coverage of idiomatic expressions.

\noindent\textit{Annotation Subjectivity.}
Human-perceived difficulty and figurative adequacy
may vary with linguistic proficiency and cultural
familiarity, despite independent human annotations
and collaborative adjudication.

\noindent\textit{Human Evaluation Scope.}
Human evaluation is conducted on a
limited scale, covering 50 Standard Bangla contexts
under gloss-given prompting for LLMs and direct translation
for NMT baselines.
Romanized Bangla and the Chittagonian
dialect are not evaluated by human reviewers.
Extending human evaluation across
other prompting strategies and linguistic representations
would provide a more comprehensive assessment.

\section*{Ethical Considerations}

All human annotators and reviewers participated
voluntarily and were compensated for their contributions
at rates consistent with local standards. Participants
were informed of the research objectives and annotation
requirements. No personally identifiable information
was collected or included in the corpus. The linguistic resources used in constructing \dataset{}
were obtained and utilized in accordance with their
respective licensing and usage conditions. The corpus
is intended for research purposes, particularly the
evaluation of figurative language understanding and
translation in low-resource linguistic settings. We acknowledge that idiomatic interpretations and
difficulty judgments may reflect annotators' linguistic
and cultural backgrounds. The inclusion of multiple
independent annotations and native-speaker verification
aims to mitigate individual biases while respecting
linguistic and cultural diversity.

\section*{AI Use Statement}

Generative AI tools were used to refine the grammar,
clarity, readability and structure of the manuscript.
These tools were not used to produce experimental
results, annotations or scientific claims. The authors
reviewed and edited all AI-assisted revisions and
assume full responsibility for the final manuscript.

\section*{Acknowledgements}

This work has been supported by the Research Center
Trustworthy Data Science and Security
(\url{https://rc-trust.ai}), one of the Research
Alliance centers within UA Ruhr
(\url{https://uaruhr.de}).
We thank all human annotators and reviewers for their
valuable contributions to corpus construction, linguistic
verification and multidimensional human evaluation.
We also acknowledge the valuable contribution of the native Chittagonian speaker.

\bibliography{custom}

\appendix


\section{Dataset and Annotation}
\label{app:dataset}


\subsection{Resource Comparison}
\label{app:resource_comparison}

The construction of \dataset{} draws on four primary
sources: Bangla Wikipedia, online reference dictionaries,
National Curriculum and Textbook Board (NCTB) grammar
textbooks and Bangla newspapers. Wikipedia content is
licensed under CC BY-SA 4.0, while reference dictionaries
are subject to applicable Open Educational Resources
(OER) or public domain terms. NCTB textbooks are freely
distributed government educational materials and newspaper
content is used for non-commercial linguistic research
under applicable fair dealing provisions.

Idioms and their meanings were manually collected from
digital sources, while printed materials were digitized
using optical character recognition (OCR). Native Bangla
speakers subsequently verified the extracted entries,
corrected spelling inconsistencies, removed duplicates,
and identified multiple idiomatic senses. All verified
entries were organized into a standardized JSON format
to facilitate computational evaluation and reproducibility.


\subsection{Corpus Construction and Verification}
\label{app:corpus_construction}

\noindent\textbf{Corpus Composition.}
\dataset{} comprises 2,023 contextualized entries
with complete input representations and English
references. Table~\ref{tab:corpus_composition}
reports difficulty distributions across corpus subsets.
The benchmark excludes entries that initially received
three different difficulty judgments.

\begin{table}[!h]
\centering
\footnotesize
\setlength{\tabcolsep}{3pt}
\renewcommand{\arraystretch}{1.08}
\begin{tabular*}{\columnwidth}{
    @{\extracolsep{\fill}}lrrrr@{}
}
\toprule
\rowcolor{tblblue}
\textbf{Subset}
& \textbf{Easy}
& \textbf{Medium}
& \textbf{Hard}
& \textbf{Total} \\
\midrule
Full corpus
& 782 & 883 & 358 & 2,023 \\
\rowcolor{tblgray}
Balanced benchmark
& 167 & 167 & 166 & 500 \\
Human evaluation
& 17 & 17 & 16 & 50 \\
\bottomrule
\end{tabular*}
\caption{Difficulty distribution across corpus subsets.}
\label{tab:corpus_composition}
\end{table}

\noindent\textbf{Chittagonian Dialect Verification.}
BanglaVerse-generated contexts underwent native-speaker
verification and editing where necessary.
Table~\ref{tab:dialect_edit_summary} reports
verification outcomes across corpus subsets.

\begin{table}[!h]
\centering
\footnotesize
\setlength{\tabcolsep}{3pt}
\renewcommand{\arraystretch}{1.08}
\begin{tabular*}{\columnwidth}{
    @{\extracolsep{\fill}}lrrr@{}
}
\toprule
\rowcolor{tblblue}
\textbf{Subset}
& \textbf{Edited}
& \textbf{Unchanged}
& \textbf{Edit rate} \\
\midrule
Full corpus
& 1,479 & 544 & 73.1\% \\
\rowcolor{tblgray}
Balanced benchmark
& 418 & 82 & 83.6\% \\
Human evaluation
& 40 & 10 & 80.0\% \\
\bottomrule
\end{tabular*}
\caption{Native-speaker verification outcomes for
Chittagonian dialect contexts.}
\label{tab:dialect_edit_summary}
\end{table}

\begin{figure}[!h]
    \centering
    \includegraphics[width=\columnwidth]
    {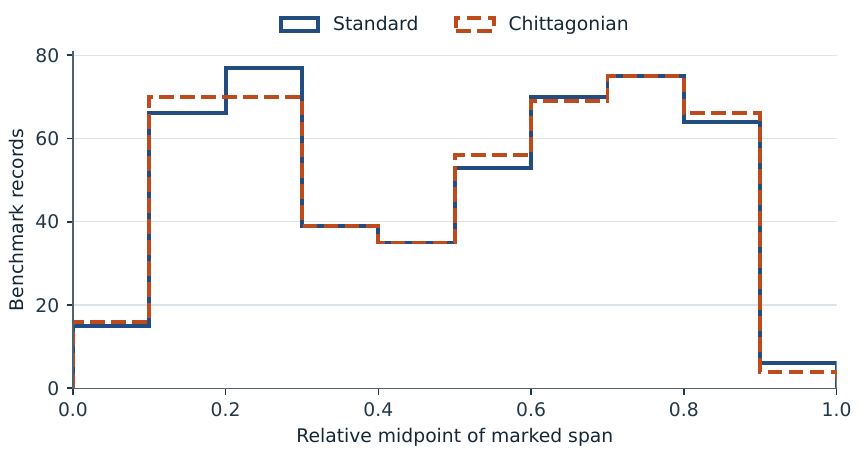}
    \caption{Relative positions of annotated idiomatic
    spans in Standard Bangla and the Chittagonian
    dialect across 500 benchmark entries. Positions
    are normalized from sentence beginning (0)
    to end (1).}
    \label{fig:idiom_position}
\end{figure}

\noindent\textbf{Idiomatic Span Verification.}
All 1,000 human-annotated idiomatic spans across
500 Standard Bangla and Chittagonian dialect contexts
match their source substrings at the annotated character
offsets, supporting span-marked prompting.
Figure~\ref{fig:idiom_position} shows similar relative
span-position distributions across both representations.

\begin{figure}[!h]
    \centering
    \includegraphics[width=0.95\columnwidth]
    {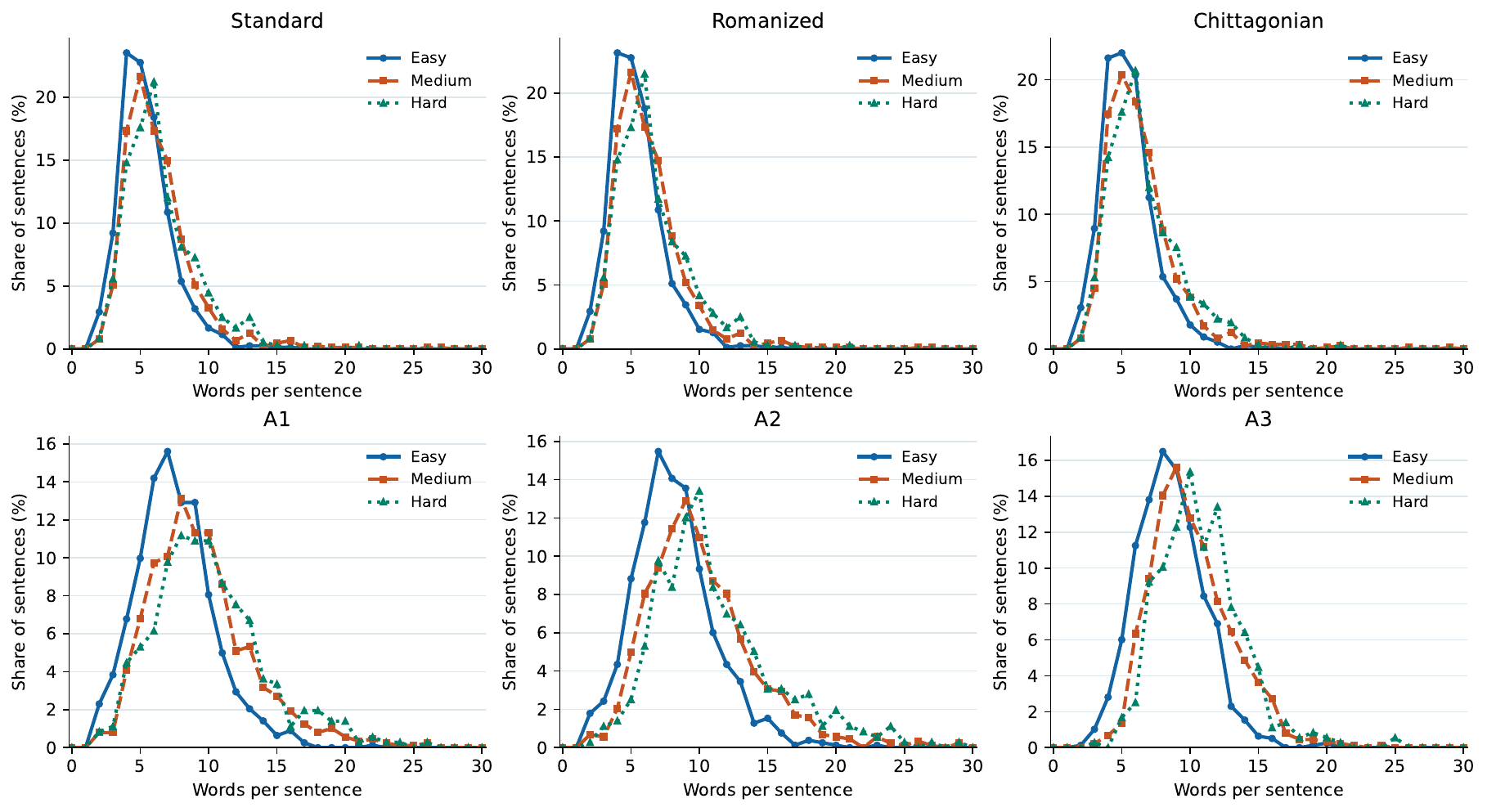}
    \caption{Sentence-length distributions across
    difficulty levels for the three linguistic input
    forms and three English references. Each curve
    is normalized within its difficulty group.}
    \label{fig:length_by_difficulty}
\end{figure}

\noindent\textbf{Sentence Length across Difficulty Levels.}
Figure~\ref{fig:length_by_difficulty} shows sentence-length
distributions for the three input forms and three English
references across difficulty levels, characterizing
surface-level variation rather than idiomatic complexity.

\subsection{Annotation and Agreement}
\label{app:annotation_agreement}

\noindent\textbf{Individual Difficulty Judgments.}
Three annotators (A1-A3) independently provide
2,023 English translations and 2,023 perceived difficulty
judgments each, totaling 12,138 human annotations.
Table~\ref{tab:individual_difficulty} shows variation
in pre-aggregation judgments, particularly for Hard labels.

\begin{table}[!h]
\centering
\footnotesize
\setlength{\tabcolsep}{4pt}
\renewcommand{\arraystretch}{1.08}

\begin{tabular*}{\columnwidth}{
    @{\extracolsep{\fill}}lrrrr@{}
}
\toprule

\rowcolor{tblblue}
\textbf{Level}
& \textbf{A1}
& \textbf{A2}
& \textbf{A3}
& \textbf{Final} \\

\midrule

Easy
& 837 & 713 & 838 & 782 \\

\rowcolor{tblgray}
Medium
& 923 & 802 & 847 & 883 \\

Hard
& 263 & 508 & 338 & 358 \\

\bottomrule
\end{tabular*}

\caption{Individual difficulty judgments before
aggregation and corresponding final labels.}
\label{tab:individual_difficulty}
\end{table}

\noindent\textbf{Difficulty Label Aggregation.}
Of the 2,023 entries, 723 (35.7\%) receive unanimous
judgments and 1,197 (59.2\%) receive two matching
judgments. The remaining 103 three-way disagreements
(5.1\%) are jointly adjudicated into 22 Easy, 45 Medium
and 36 Hard entries.

\begin{figure}[!h]
    \centering
    \includegraphics[width=\columnwidth]
    {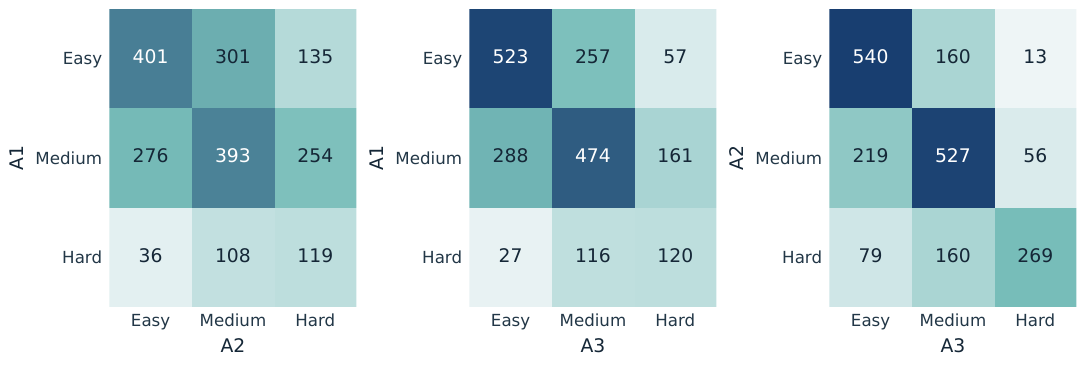}
    \caption{Pairwise difficulty judgments before
    adjudication. Diagonal cells indicate agreement,
    while off-diagonal cells indicate disagreement.}
    \label{fig:annotator_confusion}
\end{figure}

\noindent\textbf{Inter-Annotator Agreement.}
Table~\ref{tab:annotator_agreement} reports pairwise
agreement before adjudication and
Figure~\ref{fig:annotator_confusion} shows disagreement
patterns across difficulty levels.

\begin{table}[!h]
\centering
\footnotesize
\setlength{\tabcolsep}{4pt}
\renewcommand{\arraystretch}{1.08}
\begin{tabular*}{\columnwidth}{
    @{\extracolsep{\fill}}lrrr@{}
}
\toprule
\rowcolor{tblblue}
\textbf{Pair}
& \textbf{Matches}
& \textbf{Agreement (\%)}
& $\boldsymbol{\kappa}$ \\
\midrule
A1-A2 & 913   & 45.13 & 0.144 \\
\rowcolor{tblgray}
A1-A3 & 1,117 & 55.22 & 0.273 \\
A2-A3 & \best{1,336} & \best{66.04} & \best{0.474} \\
\bottomrule
\end{tabular*}
\caption{Pairwise difficulty agreement before
adjudication across 2,023 entries. $\kappa$ denotes
Cohen's kappa.}
\label{tab:annotator_agreement}
\end{table}

\noindent\textbf{English Reference Diversity.}
Three independent references capture lexical and
formulation diversity, enabling multi-reference
evaluation without reliance on a single English
rendering of idiomatic meaning.

\noindent\textbf{Annotator Backgrounds.}
The three compensated annotators comprise two university
graduates and one graduate student, all with C1-level
English proficiency.

\noindent\textbf{Translation Guidelines.}
Annotators were instructed to produce natural, fluent
English translations preserving idiomatic meaning and
context. Meaning-distorting literal translations were
discouraged in favor of equivalent idioms or paraphrases,
without introducing or omitting information.

\noindent\textbf{Difficulty Annotation Guidelines.}
Difficulty judgments consider semantic transparency,
contextual interpretation, cultural specificity and
the effort required to convey idiomatic meaning in English.

\noindent\textbf{Chittagonian Dialect Verification.}
Compensated university graduates who are native
Chittagonian speaker residing in the region verified
and edited generated contexts for linguistic naturalness,
dialectal authenticity, contextual consistency and
idiomatic meaning preservation.


\section{Experimental Setup}
\label{app:experimental_setup}

\subsection{Prompt Designs and Input Coverage}
\label{app:prompt_designs}

All LLM strategies share persona assignment and
anti-literal translation instructions, with the persona
adapted to Bangla or Chittagonian figurative language.

\begin{promptbox}{Shared System Instructions}
You are a literary translator specializing in
Bangla figurative language.

\smallskip

Do not translate word-for-word. Find a natural
English idiomatic equivalent or paraphrase if
none exists.

\tcblower

\textit{For Chittagonian dialect inputs, the persona
specifies Chittagonian figurative language.}
\end{promptbox}

The eight templates use placeholders for source
sentences, idiomatic spans and glosses, with language
descriptions and output scripts adapted to each
input representation.


\begin{promptbox}{DZ -- Zero-Shot}
\promptfield{User:}

Translate: \texttt{[SOURCE]}
\end{promptbox}


\begin{promptbox}[%
    colback=promptcream,
    colframe=promptcream,
    coltitle=promptclay,
    borderline west={2pt}{0pt}{promptclay}
]{FS -- Five-Shot Prompting}

\promptfield{Demonstrations ($i=1,\ldots,5$)}

\smallskip

\promptfield{User:}

Translate the following Bangla sentence into
natural English. Output only the translation.

\promptfield{Sentence:}
\texttt{[SOURCE$_i$]}

\smallskip

\promptfield{Assistant:}

\texttt{[HUMAN TRANSLATION$_i$]}

\tcblower

\promptfield{Target Query}

\smallskip

Translate the following Bangla sentence into
natural English. Output only the translation.

\smallskip

\promptfield{Sentence:} \texttt{[SOURCE]}

\end{promptbox}

Demonstrations alternate between user and assistant
messages and may vary across inputs, items and models.


\begin{promptbox}{CT -- Cultural Context}

Translate the following Bangla sentence into natural
English. Keep the cultural and figurative meaning,
not the literal words. Preserve culturally implied
meaning, social tone and pragmatic function.
Output only the translation.

\smallskip

\promptfield{Sentence:} \texttt{[SOURCE]}

\end{promptbox}


\begin{promptbox}{SP -- Span Marking}

The bracketed expression
\texttt{[IDIOM]...[/IDIOM]} is idiomatic.
Translate the following sentence into natural English,
preserving the expression's figurative meaning.
Do not include the markers in your answer.
Output only the translation.

\smallskip

\promptfield{Sentence:}

\texttt{[CONTEXT] [IDIOM] [SPAN] [/IDIOM] [CONTEXT]}

\end{promptbox}


\begin{promptbox}[%
    colback=promptcream,
    colframe=promptcream,
    coltitle=promptclay,
    borderline west={2pt}{0pt}{promptclay}
]{PM -- Paraphrase Pivot}

First, paraphrase the following sentence in the
source language by replacing the idiomatic expression
with its intended contextual meaning. Preserve the
original meaning without introducing new information.
Then translate the paraphrased sentence into natural
English. Perform both steps internally and output
only the final English translation.

\smallskip

\promptfield{Sentence:} \texttt{[SOURCE]}

\end{promptbox}

For Standard and Romanized Bangla, first-stage system
instructions require a source-language paraphrase,
which is supplied to the second stage for translation.


\begin{promptbox}{SD -- Stepwise Decomposition}

Process the following sentence in four steps:
identify the idiom, state its intended meaning,
produce a plain-language paraphrase and translate
that paraphrase into English.

Return only a JSON object with four string fields.
Write the first three fields in the corresponding
source representation and the final translation
in English.

\smallskip

\promptfield{Output format:}

{\ttfamily
\{\\
\quad "identified\_idiom": "...",\\
\quad "meaning": "...",\\
\quad "paraphrase": "...",\\
\quad "translation": "..."\\
\}
}

\smallskip

\promptfield{Sentence:} \texttt{[SOURCE]}

\end{promptbox}


\begin{promptbox}{OG -- Gloss Given}

Translate the following sentence into natural English.
The idiom \texttt{[IDIOM]} in it means:
\texttt{[GLOSS]}.

Output only the translation.

\smallskip

\promptfield{Sentence:} \texttt{[SOURCE]}

\end{promptbox}


\begin{promptbox}[%
    colback=promptcream,
    colframe=promptcream,
    coltitle=promptclay,
    borderline west={2pt}{0pt}{promptclay}
]{TT -- Transliteration and Normalization}

\promptfield{Romanized Bangla:}

The following sentence is Bangla written in Latin
letters. First rewrite it in Bangla script without
changing its wording or meaning, then translate the
reconstructed sentence into natural English.

Use exactly this format:

\texttt{Bangla: ... / Translation: ...}

\smallskip

\promptfield{Sentence:} \texttt{[SOURCE]}

\tcblower

\promptfield{Chittagonian Dialect:}

In one response, normalize this Chittagonian sentence
into Standard Bangla and translate its intended
meaning into natural English. Preserve all facts
and speaker perspective.

Return only a JSON object with two nonempty
string fields:

{\ttfamily
\{\\
\quad "standard\_bangla": "...",\\
\quad "translation": "..."\\
\}
}

\smallskip

\promptfield{Sentence:} \texttt{[SOURCE]}

\end{promptbox}

\begin{table*}[t]
\centering
\begingroup

\newcommand{\mcapi}[1]{%
    {\fontsize{6.5}{7}\selectfont
    \href{https://openrouter.ai/#1}{%
        \textcolor{black}{\nolinkurl{#1}}}}%
}

\newcommand{\mchf}[1]{%
    {\fontsize{6.5}{7}\selectfont
    \href{https://huggingface.co/#1}{%
        \textcolor{black}{\nolinkurl{#1}}}}%
}

\newcommand{\mcgroup}[1]{%
    \multicolumn{9}{@{}l}{\textit{\textbf{#1}}}\\
}

\scriptsize
\setlength{\tabcolsep}{2.5pt}
\setlength{\aboverulesep}{0.3pt}
\setlength{\belowrulesep}{0.3pt}
\renewcommand{\arraystretch}{1.03}
\arrayrulecolor{black}

\begin{tabularx}{\textwidth}{
    @{}
    >{\raggedright\arraybackslash}p{0.19\textwidth}
    >{\raggedright\arraybackslash}X
    c c c c c c
    >{\raggedright\arraybackslash}p{0.13\textwidth}
    @{}
}
\toprule

\textbf{Model}
& \textbf{Model Identifier}
& \textbf{Params.}
& \textbf{Lang.}
& \textbf{Mode}
& \textbf{Prec.}
& \textbf{Temp.}
& \shortstack{\textbf{Max}\\\textbf{Tokens}}
& \textbf{Decoding} \\

\midrule


\mcgroup{Proprietary Multilingual LLMs}

\textbf{GPT-6-Luna}
& \mcapi{openai/gpt-6-luna}
& Undiscl. & Multi. & API
& -- & -- & 1024
& Reasoning off where set \\

\textbf{Gemini-3.1-Flash-Lite}
& \mcapi{google/gemini-3.1-flash-lite}
& Undiscl. & Multi. & API
& -- & -- & 512
& Provider defaults \\

\midrule


\mcgroup{Open-Weight Multilingual LLMs}

\textbf{GPT-OSS-20B}
& \mcapi{openai/gpt-oss-20b}
& 21B / 3.6B & Multi. & API
& -- & 0.0 & 1024
& Low reasoning \\

\textbf{GLM-5.3-Flash}
& \mcapi{z-ai/glm-5.3-flash}
& 320B / 18B & Multi. & API
& -- & 0.0 & 1024
& Low reasoning \\

\textbf{Qwen-3.8-27B}
& \mcapi{qwen/qwen3.8-27b}
& 27B & Multi. & API
& -- & 0.0 & 512
& Reasoning off \\

\textbf{Llama-3.1-8B}
& \mcapi{meta-llama/llama-3.1-8b-instruct}
& 8B & Multi. & API
& -- & 0.0 & 1024
& Other settings default \\

\midrule


\mcgroup{Bangla-Specialized LLMs}

\textbf{TigerLLM-12B}
& \mchf{md-nishat-008/TigerLLM-12B-it}
& 12.2B & Bn/En & GPU
& BF16 & 0.0 & 1024
& Non-quantized \\

\textbf{BanglaLlama-8B}
& \mchf{BanglaLLM/BanglaLLama-3.1-8b-bangla-alpaca-orca-instruct-v0.0.1}
& 8B & Bn/En & GPU
& BF16 & 0.0 & 1024
& Non-quantized \\

\midrule


\mcgroup{Direct Machine Translation Baselines}

\textbf{IndicTrans2-1B}
& \mchf{ai4bharat/indictrans2-indic-en-1B}
& 1B & Indic/En & GPU
& FP16 & N/A & 256
& Beam search ($k=5$) \\

\textbf{NLLB-200-600M}
& \mchf{facebook/nllb-200-distilled-600M}
& 600M & Multi. & GPU
& FP16 & N/A & 256
& Beam search ($k=5$) \\

\bottomrule
\end{tabularx}

\caption{Model identifiers and inference configurations.
Parameter counts denote total/active parameters where
applicable. Multi.: multilingual; Bn/En: Bangla/English;
Indic/En: Indic languages/English; Undiscl.: undisclosed.
Dashes indicate unspecified or provider-managed settings.}
\label{tab:model_config}

\endgroup
\end{table*}

\noindent\textbf{Input Coverage.}
Six strategies (DZ, FS, CT, PM, SD and OG) apply
to all inputs. SP applies to Standard Bangla and
the Chittagonian dialect, while TT applies to Romanized
Bangla and the Chittagonian dialect. This results in
seven, seven and eight strategies, respectively,
totaling 22 input--prompt combinations per LLM.

\subsection{Model Configuration and Coverage}
\label{app:model_coverage}

\noindent\textbf{Model Configuration.}
Six multilingual LLMs were accessed through
OpenRouter\footnote{\url{https://openrouter.ai}},
while two Bangla-specialized LLMs and two NMT
baselines were obtained from
Hugging Face\footnote{\url{https://huggingface.co}}.
The Bangla-specialized models were executed on
A100 GPUs, while NMT baselines performed direct
translation without strategy-specific prompting.
Table~\ref{tab:model_config} details the
model identifiers and inference configurations.

\noindent\textbf{Experimental Coverage.}
Each LLM covers 500 entries across 22 input--prompt
combinations (11,000 translations), while each NMT
baseline covers three input forms (1,500 translations).
The eight LLMs and two NMT baselines account for
91,000 planned translations, representing final
translation conditions rather than inference requests.

\noindent\textbf{Output Availability.}
All systems except BanglaLlama-8B achieve complete
coverage. BanglaLlama-8B produces 5,975 translations,
bringing the total to 85,975 available translations.
It is excluded from aggregate comparisons requiring
complete input--prompt coverage.

\noindent\textbf{Compute Usage.}
Local generation and evaluation were conducted on
single-GPU instances equipped with an NVIDIA A100 GPU
(80 GB VRAM), 16 CPU cores and 128 GB of RAM.
Across generation and evaluation, the experiments
required approximately 100-120 GPU-hours.


\section{Automatic Evaluation}
\label{app:automatic_results}




\subsection{Prompt Effects across Inputs and Difficulty}
\label{app:prompt_analysis}

We further examine prompt effectiveness across input
representations and difficulty levels using COMET and
XCOMET. All comparisons consider the seven LLMs with
complete experimental coverage.

\begin{figure}[!h]
    \centering
    \includegraphics[width=\columnwidth]{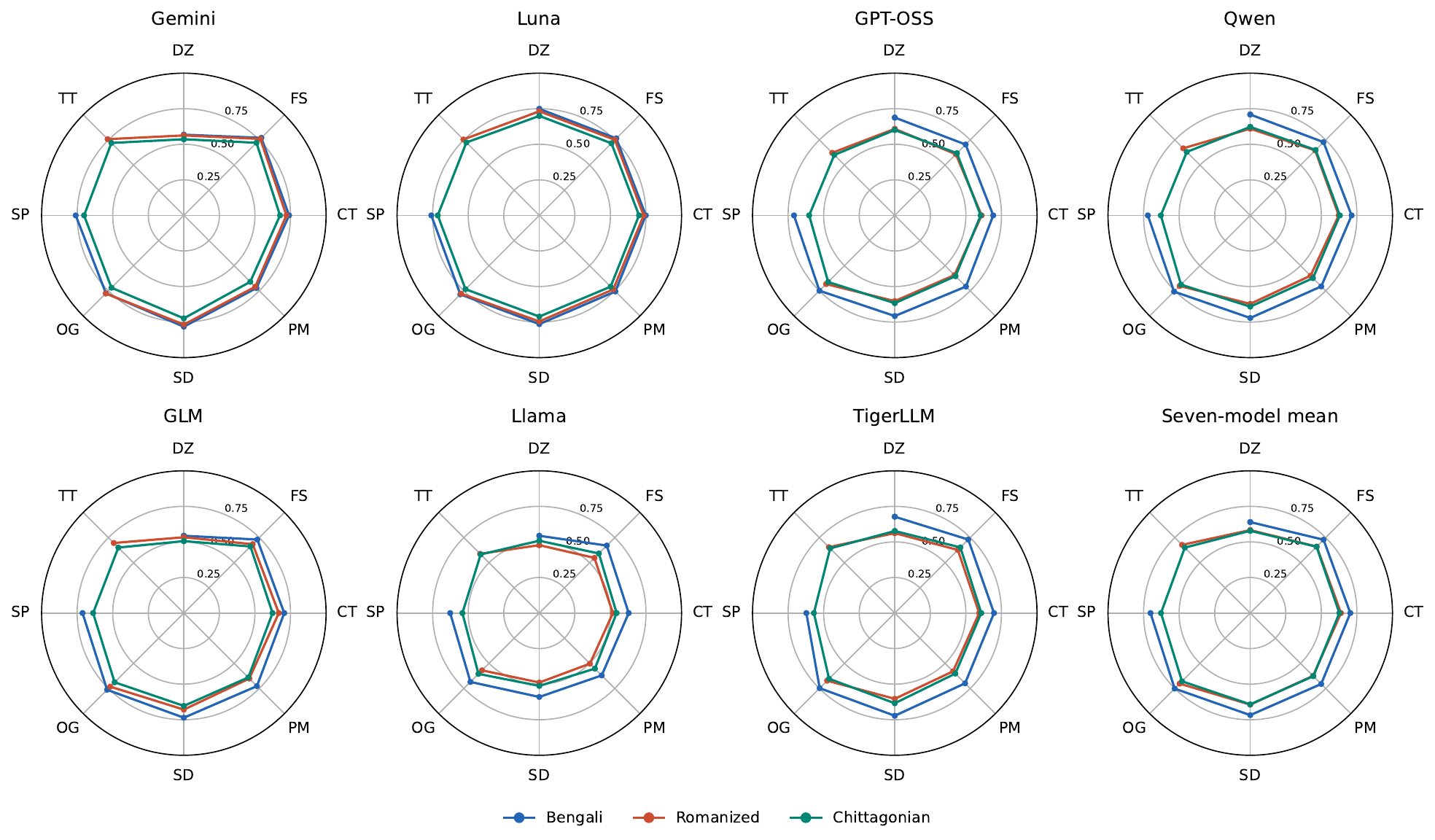}
    \caption{COMET prompt profiles across models and input
    representations. Each applicable condition averages
    500 entries. Gaps indicate inapplicable strategies.}
    \label{fig:comet_prompt_profiles}
\end{figure}

\begin{figure}[!h]
    \centering
    \includegraphics[width=\columnwidth]{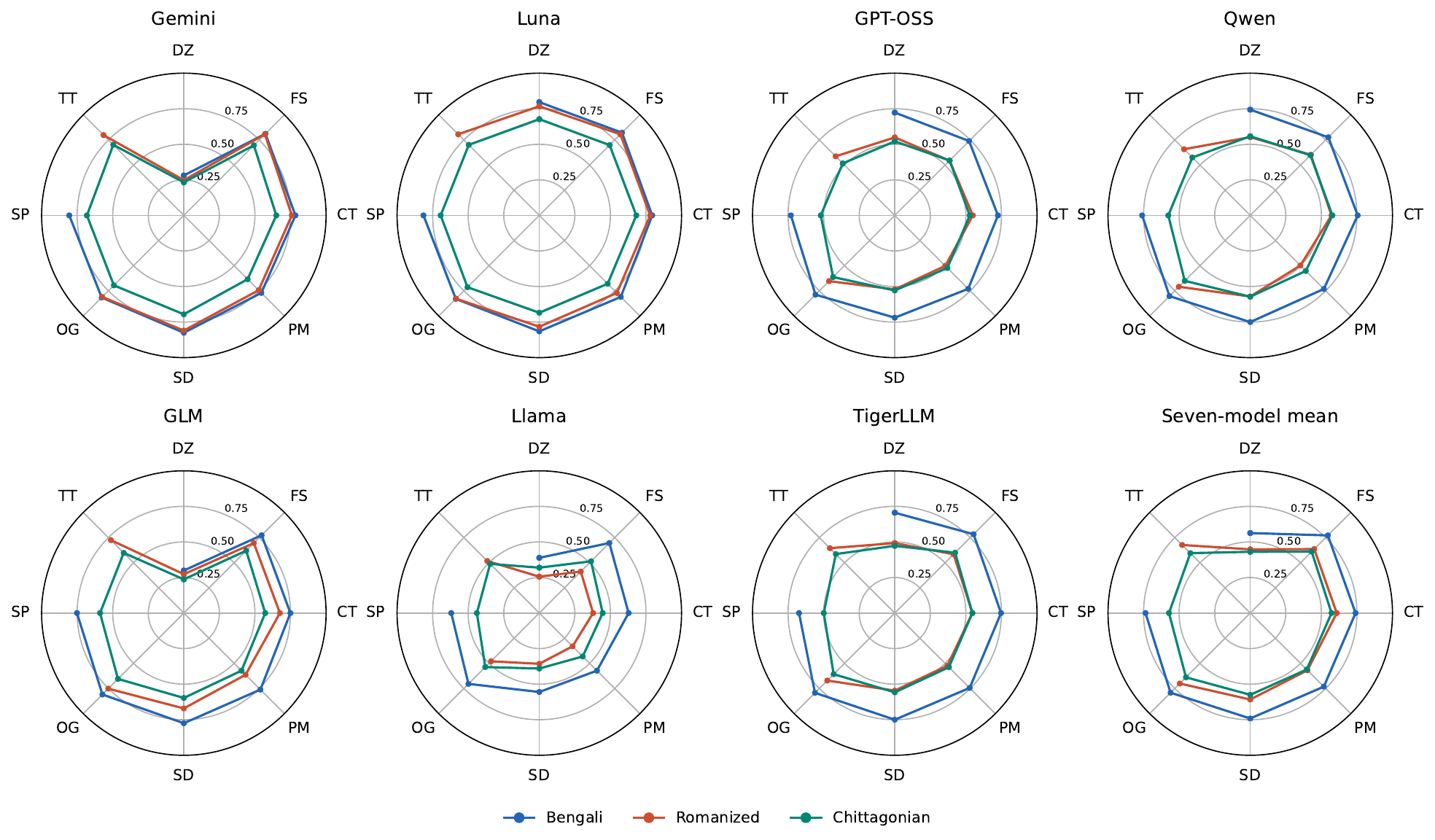}
    \caption{XCOMET prompt profiles across models and input
    representations under all applicable strategies.}
    \label{fig:xcomet_prompt_profiles}
\end{figure}

\noindent\textbf{Prompt Profiles.}
Figures~\ref{fig:comet_prompt_profiles}
and~\ref{fig:xcomet_prompt_profiles} illustrate
prompt-specific performance across models and input
representations under all applicable strategies.

\begin{figure}[!h]
    \centering
    \includegraphics[width=\columnwidth]{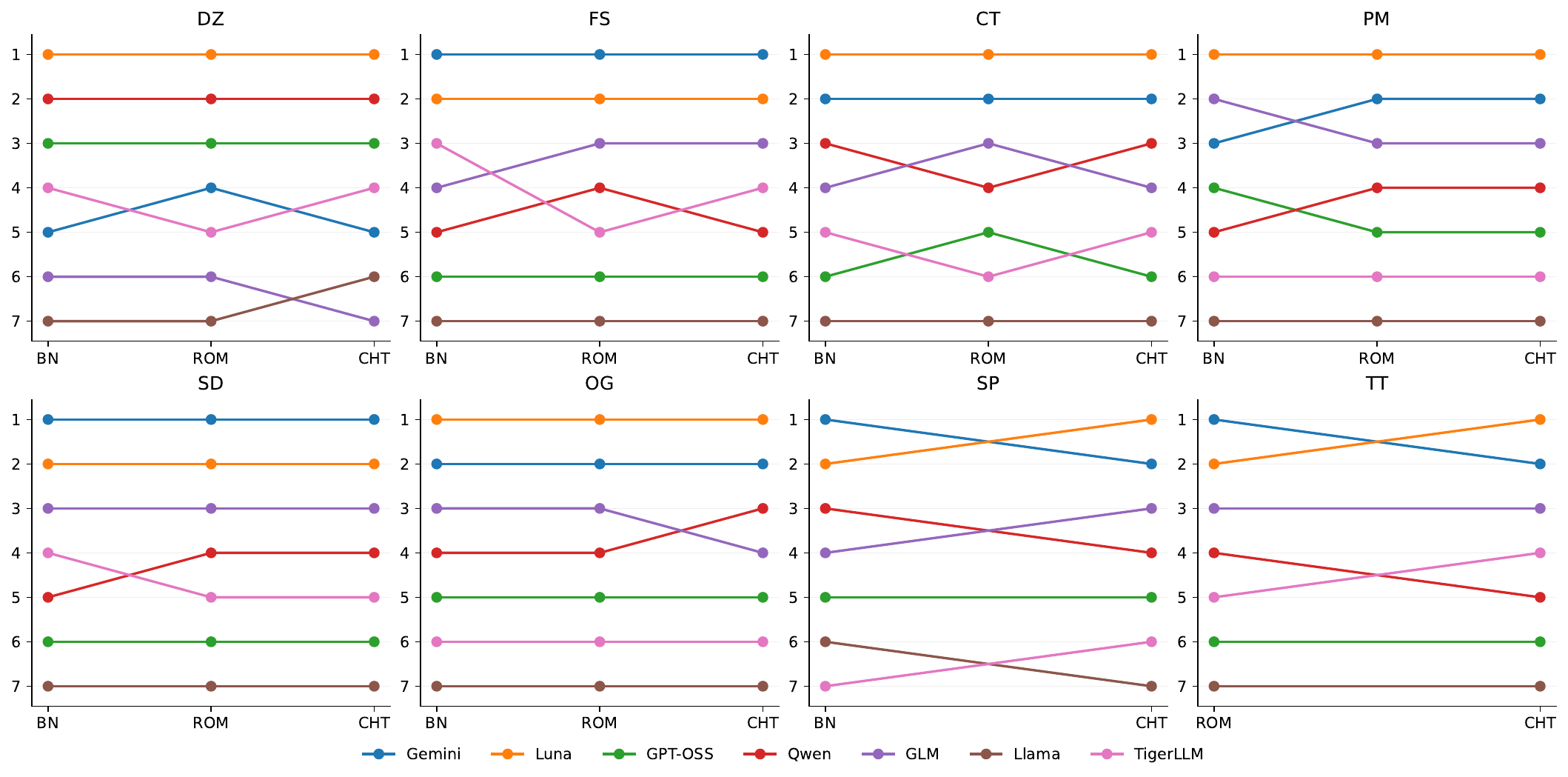}
    \caption{COMET-based rankings of the seven fully
    covered LLMs under individual prompting strategies.
    BN, ROM and CHT denote Standard Bangla, Romanized
    Bangla and Chittagonian dialect, respectively.}
    \label{fig:comet_model_rankings}
\end{figure}

\begin{figure}[!h]
    \centering
    \includegraphics[width=\columnwidth]{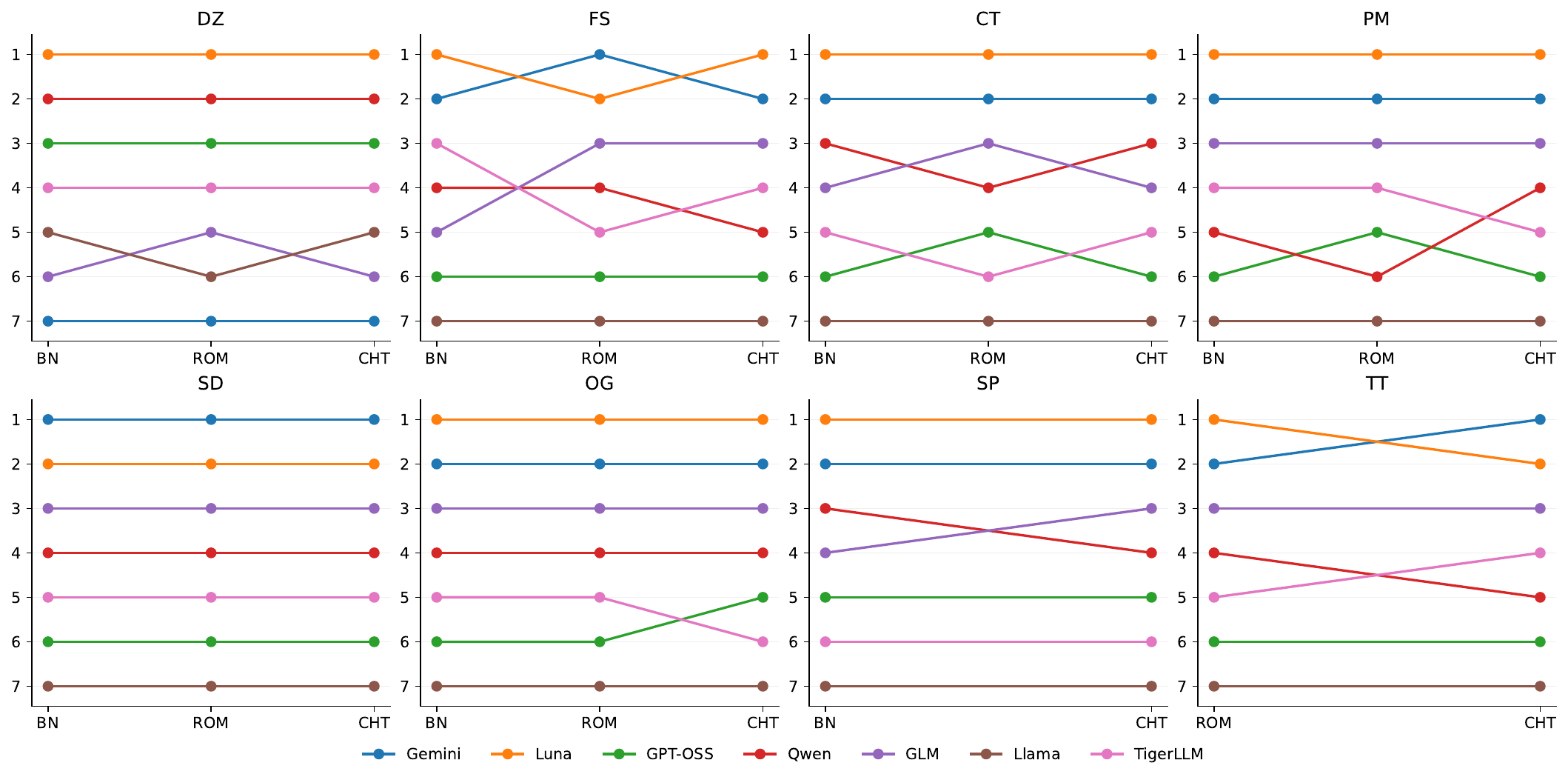}
    \caption{XCOMET-based model rankings across prompting
    strategies and input representations.}
    \label{fig:xcomet_model_rankings}
\end{figure}

\noindent\textbf{Model Rankings.}
Figures~\ref{fig:comet_model_rankings}
and~\ref{fig:xcomet_model_rankings} compare relative
model performance across prompting strategies,
input representations and evaluation metrics.

\begin{figure}[!h]
    \centering
    \includegraphics[width=\columnwidth]{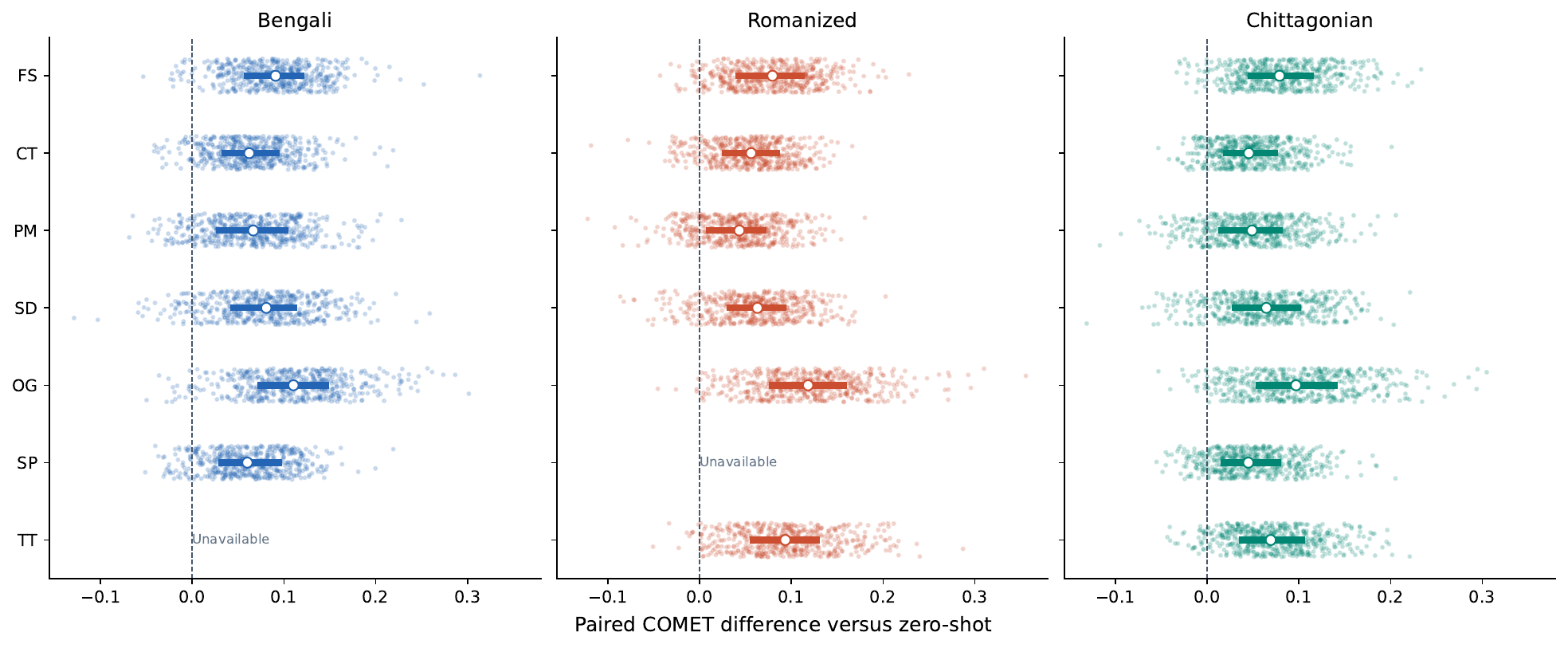}
    \caption{Item-level COMET gains over zero-shot
    translation. Dots represent seven-model mean
    differences for individual entries, bars indicate
    interquartile ranges and circles denote medians.}
    \label{fig:comet_prompt_gains}
\end{figure}

\begin{figure}[!h]
    \centering
    \includegraphics[width=\columnwidth]{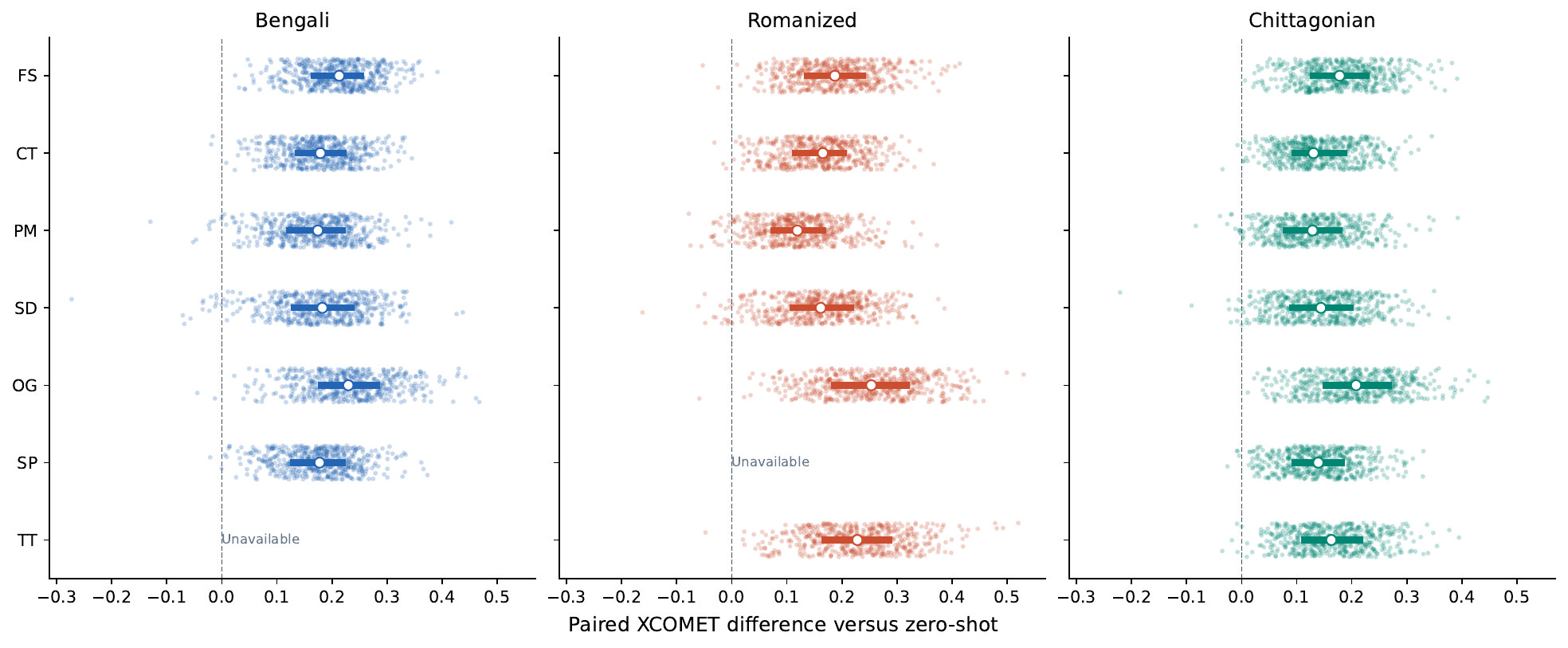}
    \caption{Item-level XCOMET gains over zero-shot
    translation across applicable prompting strategies
    and input representations.}
    \label{fig:xcomet_prompt_gains}
\end{figure}

\noindent\textbf{Gains over Zero-Shot.}
Figures~\ref{fig:comet_prompt_gains}
and~\ref{fig:xcomet_prompt_gains} present paired
item-level differences against zero-shot translation,
characterizing the effectiveness and variability
of each prompting strategy across the same 500 entries.

\begin{figure}[!h]
    \centering
    \includegraphics[width=\columnwidth]{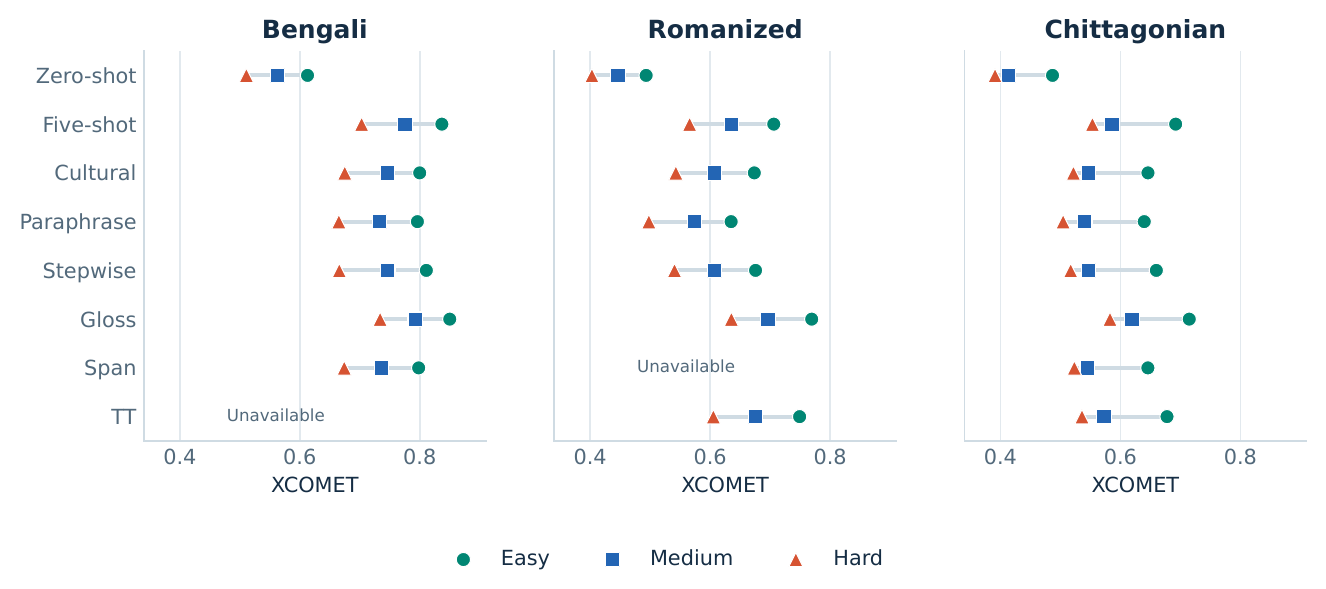}
    \caption{Mean XCOMET scores across difficulty levels,
    prompting strategies and input representations.
    Gray segments indicate the observed score range
    within each row.}
    \label{fig:xcomet_difficulty_prompt}
\end{figure}

\noindent\textbf{Difficulty-Specific Performance.}
Figure~\ref{fig:xcomet_difficulty_prompt} examines
variation in translation performance across
difficulty levels under individual prompting
strategies.

\subsection{Robustness of Prompt Effects}
\label{app:statistical_analysis}

\begin{figure}[!h]
    \centering
    \includegraphics[width=\columnwidth]{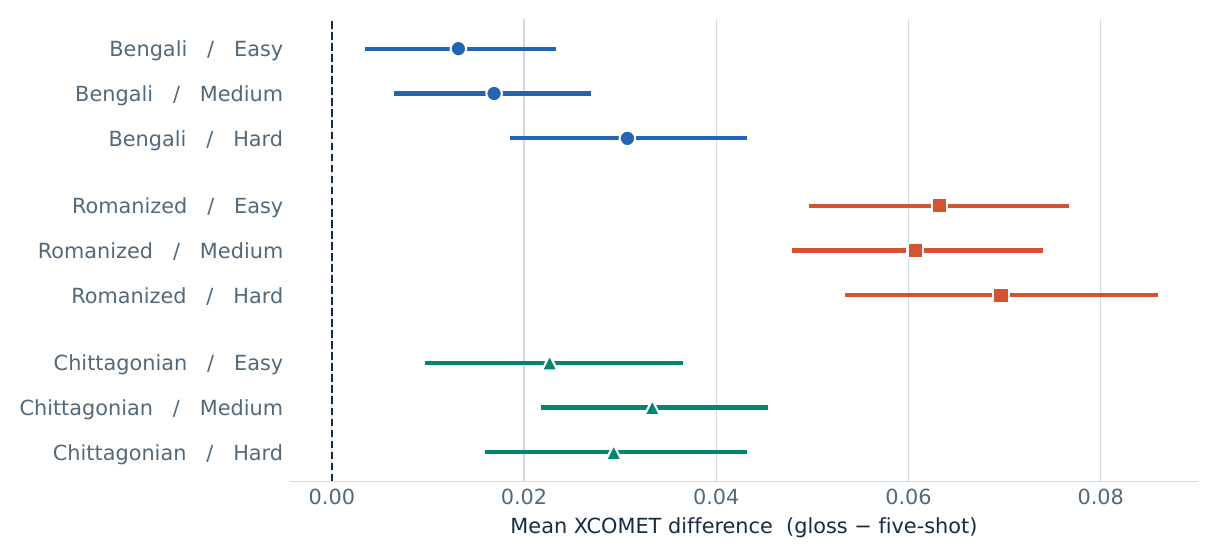}
    \caption{Gloss-based prompting advantage across
    difficulty levels. Points represent mean paired
    XCOMET differences and bars indicate pointwise
    95\% percentile bootstrap confidence intervals.}
    \label{fig:gloss_advantage_difficulty}
\end{figure}

Figure~\ref{fig:gloss_advantage_difficulty} examines
the variation in gloss-based prompting gains across
difficulty levels using paired XCOMET differences.
Pointwise 95\% bootstrap confidence intervals are
estimated from 10,000 resamples within each difficulty
group, retaining the corresponding scores from all
seven models. Intervals are unadjusted for multiple
comparisons.

\section{Human Evaluation}
\label{app:human_evaluation}

\subsection{Evaluation Rubric and Reviewer Agreement}
\label{app:reviewer_agreement}

Three reviewers independently assessed each translation
on figurative adequacy, fluency, hallucination and
omission using a three-point scale (0-2). Higher
adequacy and fluency scores indicate better translations,
while higher hallucination and omission scores indicate
more severe errors. Reviewer agreement was measured
before aggregating individual ratings.

\noindent\textbf{Human Evaluation Dimensions.}
Reviewers independently assess each translation across
four complementary dimensions using a three-point ordinal
scale (0-2). Figurative adequacy and fluency measure
translation quality, whereas hallucination and omission
measure error severity.

\begin{itemize}
    \item \textbf{Figurative Adequacy ($\uparrow$).}
    Measures the extent to which the English translation
    conveys the intended nonliteral meaning of the Bangla
    idiom in context, rather than reproducing its literal
    interpretation. A score of 0 indicates incorrect
    meaning, 1 indicates partially preserved meaning,
    and 2 indicates accurate preservation of figurative
    meaning.

    \item \textbf{Fluency ($\uparrow$).}
    Measures the grammaticality and naturalness of the
    English translation. A score of 0 indicates poor
    fluency, 1 indicates moderate fluency with linguistic
    imperfections and 2 indicates grammatical and
    natural English.

    \item \textbf{Hallucination ($\downarrow$).}
    Measures the extent to which the translation introduces
    unsupported information not present in the source.
    A score of 0 indicates no meaningful hallucination,
    1 indicates minor unsupported additions and 2
    indicates major unsupported additions.
    For example, translating ``He failed because he acted
    too hastily'' as ``He failed because he acted too
    hastily and ignored his father's advice'' introduces
    unsupported information about the father's advice.

    \item \textbf{Omission ($\downarrow$).}
    Measures the extent to which the translation excludes
    essential meaning, contextual information or semantic
    relationships expressed in the source. A score of 0
    indicates no meaningful omission, 1 indicates minor
    or partial omission and 2 indicates severe omission.
    For example, translating ``She succeeded through
    persistence despite repeated difficulties'' as
    ``She succeeded'' omits the persistence and adversity
    central to the source meaning.
\end{itemize}

\noindent\textbf{Independent and Blinded Evaluation.}
Model identities and prompting conditions were hidden
from reviewers and translation order was shuffled
for each reviewer. Reviewers were provided with the
Bangla idiom, its gloss, the contextual sentence and
three independently annotated English references.
The references served as guidance rather than the
only acceptable translations. Reviewers assessed
each output independently, including incomplete
translations, wrong-language responses and
explanation-like outputs, without sharing ratings
during evaluation.

\subsection{System-Level Human Evaluation}
\label{app:human_system_results}

\begin{figure}[!h]
    \centering
    \includegraphics[width=\columnwidth]{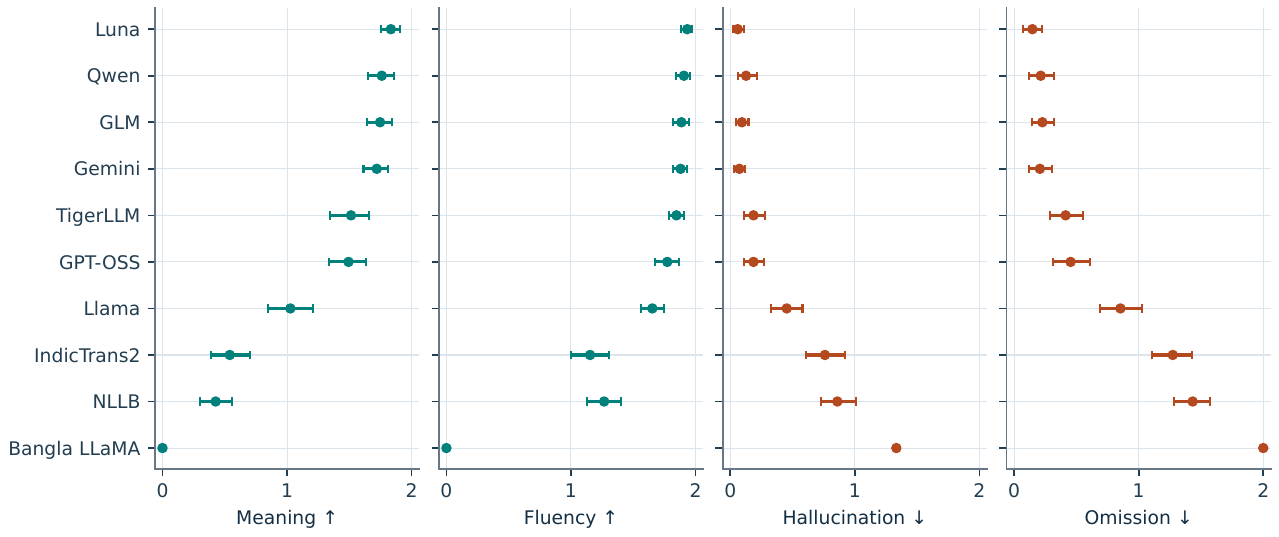}
    \caption{Human evaluation across ten systems and four
    dimensions. Scores are averaged across three reviewers,
    with confidence intervals estimated from 3,000 context
    resamples. LLMs receive the gloss, while NMT systems
    perform direct translation.}
    \label{fig:human_system_scores}
\end{figure}

Figure~\ref{fig:human_system_scores} presents human
evaluation across ten systems on the same 50 Standard
Bangla contexts.

\begin{figure}[!h]
    \centering
    \includegraphics[width=\columnwidth]{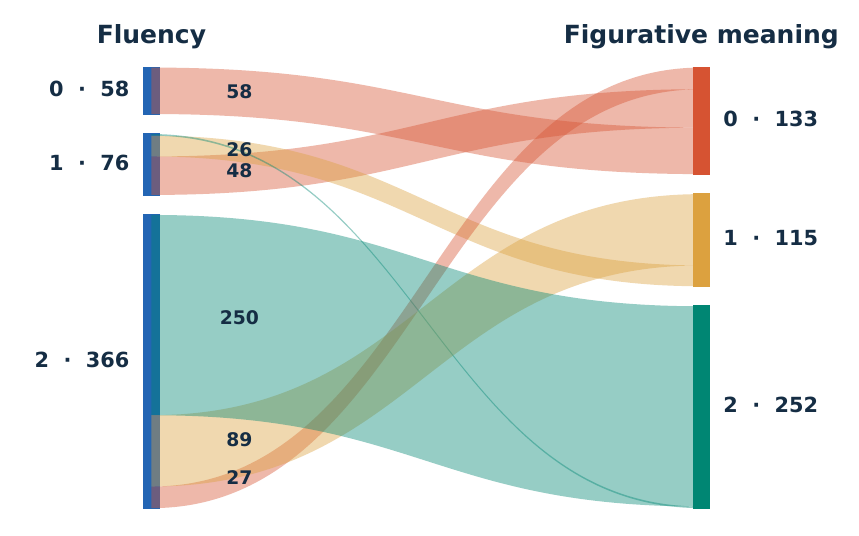}
    \caption{Relationship between median fluency and
    figurative adequacy ratings across 500 translations.
    Ribbon widths represent the number of translations,
    and colors distinguish adequacy scores.}
    \label{fig:fluency_meaning}
\end{figure}

\begin{figure}[!h]
    \centering
    \includegraphics[width=\columnwidth]{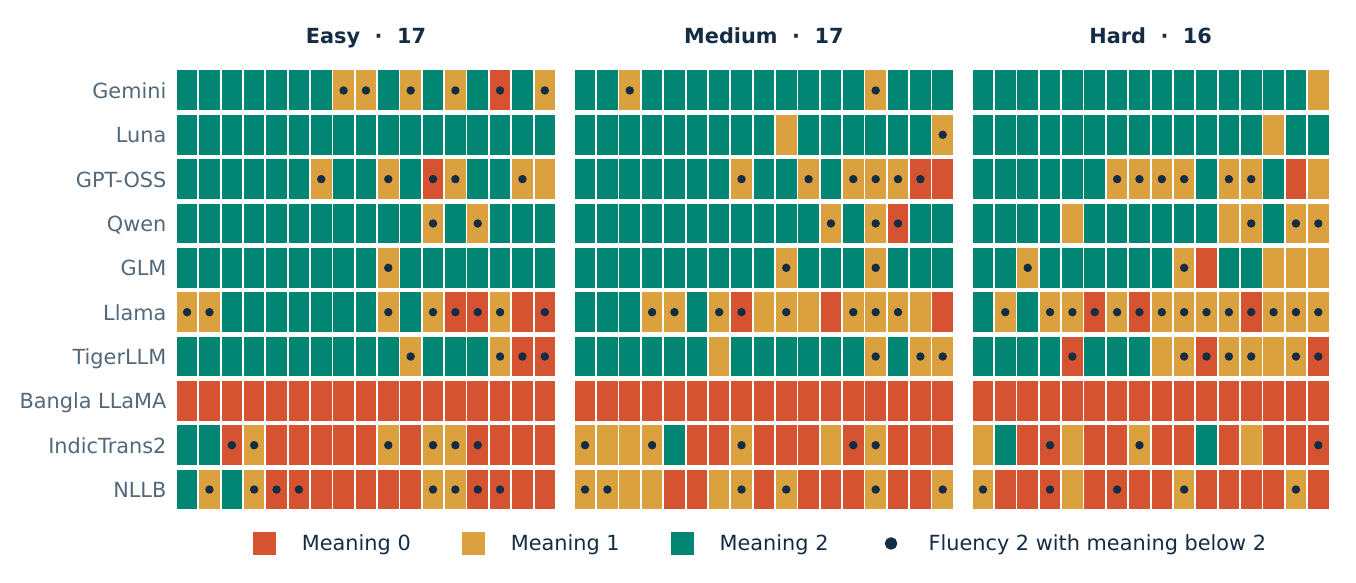}
    \caption{Context-level human evaluation across ten
    systems. Columns represent matched contexts grouped
    by difficulty. Dots identify the 116 translations
    with maximum median fluency but lower median
    figurative adequacy.}
    \label{fig:context_human_scores}
\end{figure}

\noindent\textbf{Fluency and Figurative Adequacy.}
Figures~\ref{fig:fluency_meaning}
and~\ref{fig:context_human_scores} illustrate
discrepancies between fluency and figurative adequacy
across individual translations and systems.

\subsection{Human--Metric Alignment}
\label{app:metric_alignment}

\begin{figure}[!h]
    \centering
    \includegraphics[width=\columnwidth]{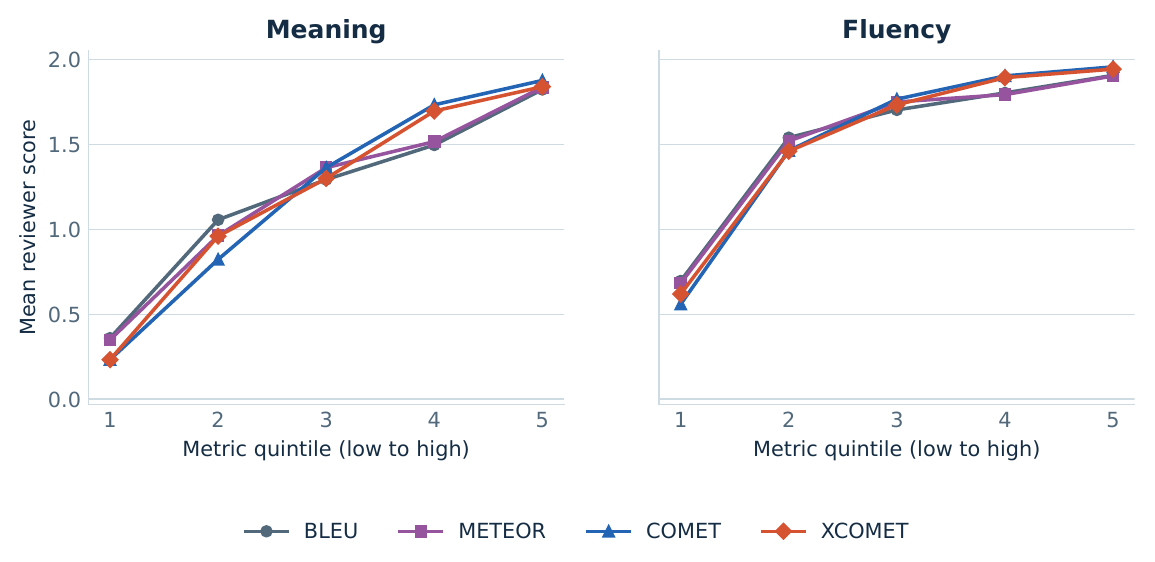}
    \caption{Mean human ratings across automatic metric
    quintiles for the same 500 translations. Tied scores
    receive average ranks, resulting in potentially
    unequal quintile sizes.}
    \label{fig:human_metric_quintiles}
\end{figure}

Figure~\ref{fig:human_metric_quintiles} examines
how human judgments vary across automatic metric
score distributions.

\section{Additional Qualitative Examples}
\label{app:qualitative_examples}

\subsection{Translation Errors and Semantic Variation}
\label{app:qualitative_errors}

\begingroup

\definecolor{hHeader}{HTML}{DFEEF0}
\definecolor{hStripe}{HTML}{F5F8FA}
\definecolor{hGreen}{HTML}{D5EFDF}
\definecolor{hAmber}{HTML}{FFF0CE}
\definecolor{hRed}{HTML}{F9DCE0}
\definecolor{hRule}{HTML}{B2C5CB}

\providecommand{\HG}[1]{}
\providecommand{\HA}[1]{}
\providecommand{\HR}[1]{}

\renewcommand{\HG}[1]{{\sethlcolor{hGreen}\hl{#1}}}
\renewcommand{\HA}[1]{{\sethlcolor{hAmber}\hl{#1}}}
\renewcommand{\HR}[1]{{\sethlcolor{hRed}\hl{#1}}}

\newcommand{\qsetup}{%
    \fontsize{7}{8}\selectfont
    \setlength{\tabcolsep}{2pt}%
    \renewcommand{\arraystretch}{1.06}%
    \setlength{\aboverulesep}{0.3pt}%
    \setlength{\belowrulesep}{0.3pt}%
    \arrayrulecolor{hRule}%
}

\newcommand{\qpromptsetup}{%
    \qsetup
    \fontsize{6.5}{7.5}\selectfont
    \setlength{\tabcolsep}{1.5pt}%
}

\newcommand{\qscores}[5]{%
    \par\noindent
    {\fontsize{6}{7}\selectfont
    \textcolor{gray}{%
        R: #1;\ M: #2;\ B: #3;\ C: #4;\ X: #5%
    }}%
}

We present additional examples of literal interpretation,
semantic distortion, hallucination and prompt-induced
variation. Highlights indicate \HG{preserved meaning},
\HA{partial meaning or shifts in emphasis} and
\HR{changed meaning}.

\begin{table}[!h]
\centering
\qsetup

\begin{tabularx}{\columnwidth}{
    @{}>{\raggedright\arraybackslash}p{0.16\columnwidth}
    >{\raggedright\arraybackslash}X@{}
}
\toprule
\rowcolor{hHeader}
\textbf{Idiom} &
\bng{Aakashkusum} (Flower in the sky) \\

\textbf{Gloss} &
\bng{Asm/bhb kl/pna} (An impossible dream) \\

\textbf{Context} &
\bng{{O}sb Aakashkusum ebheb smy nSh/T ker labh
en{I}, bas/teb ipher Es.} \\

\midrule

\textbf{A1} &
There's no point in wasting time
\HG{imagining the impossible}, come back to reality. \\

\textbf{A2} &
There is no point in wasting time on such
\HG{pipe dreams}, come back to reality. \\

\textbf{A3} &
There is no use wasting time on
\HG{impossible dreams}, come back to reality. \\

\bottomrule
\end{tabularx}

\vspace{2pt}

\begin{tabularx}{\columnwidth}{
    @{}>{\raggedright\arraybackslash}p{0.23\columnwidth}
    >{\raggedright\arraybackslash}X@{}
}
\toprule
\rowcolor{hHeader}
\textbf{System} & \textbf{Translation and Scores} \\
\midrule

Qwen-3.8-27B &
There's no point wasting time on such
\HG{pipe dreams}; come back to reality.
\qscores{2/2/2}{2.00}{52.89}{.933}{.922} \\

\rowcolor{hStripe}
GPT-6-Luna &
There's no point wasting time on these
\HG{impossible fantasies}. Come back to reality.
\qscores{2/2/2}{2.00}{23.81}{.925}{.961} \\

NLLB-200-600M &
It's no use wasting your time thinking about
\HR{the skies}, come back to reality.
\qscores{1/1/0}{0.67}{29.99}{.872}{.849} \\

\rowcolor{hStripe}
IndicTrans2-1B &
There's no point in wasting time thinking about
those \HR{celestial bodies}, come back to reality.
\qscores{1/1/0}{0.67}{41.54}{.853}{.831} \\

\bottomrule
\end{tabularx}

\caption{Literal interpretation of \bng{Aakashkusum}
(Medium). R: individual figurative adequacy ratings;
M: mean rating; B: BLEU; C: COMET; X: XCOMET.
LLMs use OG; NMT systems translate directly.}
\label{tab:qual_literal_sky}
\end{table}


\begin{table}[!h]
\centering
\qsetup

\begin{tabularx}{\columnwidth}{
    @{}>{\raggedright\arraybackslash}p{0.16\columnwidth}
    >{\raggedright\arraybackslash}X@{}
}
\toprule
\rowcolor{hHeader}
\textbf{Idiom} &
\bng{gteshacna} (Grieving over the past) \\

\textbf{Gloss} &
\bng{Atiit krRtkaer/Jr jnY eshak ba ekhd;
Atiit ibSheJr jnY Anutap}
(Sorrow or regret over past actions or events) \\

\textbf{Context} &
\bng{gtsY eshacna nais/t.} \\

\midrule

\textbf{A1} &
There is no point in
\HG{grieving over what is past}. \\

\textbf{A2} &
There is no point in
\HG{grieving over what is past}. \\

\textbf{A3} &
There is no use
\HG{mourning what has already happened}. \\

\bottomrule
\end{tabularx}

\vspace{2pt}

\begin{tabularx}{\columnwidth}{
    @{}>{\raggedright\arraybackslash}p{0.23\columnwidth}
    >{\raggedright\arraybackslash}X@{}
}
\toprule
\rowcolor{hHeader}
\textbf{System} & \textbf{Translation and Scores} \\
\midrule

GLM-5.3-Flash &
There's no use \HA{crying over spilt milk}.
\qscores{2/0/0}{0.67}{6.50}{.590}{.710} \\

\rowcolor{hStripe}
TigerLLM-12B &
No use \HA{crying over spilled milk}.
\qscores{2/0/0}{0.67}{4.64}{.565}{.679} \\

GPT-6-Luna &
There's no point \HG{crying over what's past}.
\qscores{2/2/2}{2.00}{9.27}{.848}{.929} \\

\rowcolor{hStripe}
IndicTrans2-1B &
Do not \HG{regret the past}.
\qscores{2/2/2}{2.00}{6.09}{.641}{.905} \\

\bottomrule
\end{tabularx}

\caption{Reviewer disagreement over an English
idiomatic equivalent for \bng{gteshacna} (Hard).
Score notation follows Table~\ref{tab:qual_literal_sky}.}
\label{tab:qual_reviewer_disagreement}
\end{table}


\begin{table}[!h]
\centering
\qsetup

\begin{tabularx}{\columnwidth}{
    @{}>{\raggedright\arraybackslash}p{0.16\columnwidth}
    >{\raggedright\arraybackslash}X@{}
}
\toprule
\rowcolor{hHeader}
\textbf{Idiom} &
\bng{An/triTpuin} (An inner prick) \\

\textbf{Gloss} &
\bng{AlekK AenYr HrRdey Aaghat edya}
(Hurting another person's feelings without their awareness) \\

\textbf{Context} &
\bng{An/triTpuin s/bbhab Aenk smy dam/ptY
kleHr karn Hey darhay.} \\

\midrule

\textbf{A1} &
The nature of \HG{unintentionally hurting}
someone's heart often becomes a cause of marital strife. \\

\textbf{A2} &
A tendency to \HG{harbor inner grievances}
  often cause marital dispute.\\

\textbf{A3} &
The habit of \HG{secretly hurting} another person's
feelings often leads to conflict between spouses. \\

\bottomrule
\end{tabularx}

\vspace{2pt}

\begin{tabularx}{\columnwidth}{
    @{}>{\raggedright\arraybackslash}p{0.23\columnwidth}
    >{\raggedright\arraybackslash}X@{}
}
\toprule
\rowcolor{hHeader}
\textbf{System} & \textbf{Translation and Scores} \\
\midrule

GPT-6-Luna &
The habit of \HG{secretly hurting} others' feelings
often becomes a source of marital conflict.
\qscores{2/2/2}{2.00}{15.95}{.856}{.864} \\

\rowcolor{hStripe}
Qwen-3.8-27B &
A tendency to wound others' feelings
\HG{without realizing it} often becomes the cause
of marital conflict.
\qscores{2/2/2}{2.00}{8.38}{.814}{.872} \\

IndicTrans2-1B &
Introversion is often the cause of marital discord
\HR{in the 9th century BC}.
\qscores{0/0/0}{0.00}{6.23}{.640}{.304} \\

\rowcolor{hStripe}
NLLB-200-600M &
\HR{Intimacy} is often the cause of marital strife.
\qscores{0/0/0}{0.00}{10.87}{.696}{.600} \\

\bottomrule
\end{tabularx}

\caption{Semantic distortion and hallucination for
\bng{An/triTpuin} (Hard).
Score notation follows Table~\ref{tab:qual_literal_sky}.}
\label{tab:qual_hallucination}
\end{table}

\noindent\textbf{Human-Evaluated Translation Errors.}
Table~\ref{tab:qual_literal_sky} illustrates literal
interpretations that retain high automatic scores
despite reduced figurative adequacy.
Table~\ref{tab:qual_reviewer_disagreement} shows
reviewer disagreement over an English idiomatic
equivalent, while Table~\ref{tab:qual_hallucination}
illustrates unsupported content and semantic distortion.

\noindent\textbf{Prompt-Induced Semantic Variation.}
Tables~\ref{tab:qual_prompt_sky},
\ref{tab:qual_prompt_wood} and
\ref{tab:qual_prompt_regret} illustrate semantic
variation across prompting strategies and input
representations.


\begin{table}[!h]
\centering
\qpromptsetup

\begin{tabularx}{\columnwidth}{
    @{}>{\raggedright\arraybackslash}p{0.13\columnwidth}
    >{\raggedright\arraybackslash}X@{}
}
\toprule
\rowcolor{hHeader}
\textbf{Idiom} &
\bng{Aakashkusum} (Flower in the sky) \\

\textbf{Gloss} &
\bng{Asm/bhb kl/pna} (An impossible dream) \\

\midrule

\textbf{BN} &
\bng{{O}sb Aakashkusum ebheb smy nSh/T ker labh
en{I}, bas/teb ipher Es.} \\

\textbf{ROM} &
Osob akashkusum bhebe shomoy noshto kore labh nei,
bastobota fire esho. \\

\textbf{CHT} &
\bng{iHJa{I}n Aakashkusum bhaibeJer smJ nSh/T
gir labh na{I}, bas/tbt iphir Aa{I}eJa.} \\

\midrule

\textbf{A1} &
There's no point in wasting time
\HG{imagining the impossible}, come back to reality. \\

\textbf{A2} &
There is no point in wasting time on such
\HG{pipe dreams}, come back to reality. \\

\textbf{A3} &
There is no use wasting time on
\HG{impossible dreams}, come back to reality. \\

\bottomrule
\end{tabularx}

\vspace{2pt}

\begin{tabularx}{\columnwidth}{
    @{}>{\raggedright\arraybackslash}p{0.07\columnwidth}
    >{\raggedright\arraybackslash}X
    >{\raggedright\arraybackslash}X
    >{\raggedright\arraybackslash}X@{}
}
\toprule
\rowcolor{hHeader}
\textbf{P} &
\textbf{BN} &
\textbf{ROM} &
\textbf{CHT} \\
\midrule

\textbf{DZ} &
There's no point wasting time on such
\HG{airy fantasies}. Come back to reality. &
Wasting time daydreaming about a
\HR{perfect sky} brings you no benefit;
come back to reality. &
Chasing after \HA{daydreams} is a waste of time;
come back to reality. \\

\rowcolor{hStripe}
\textbf{FS} &
You won't get anything from wasting time on such
\HG{pipe dreams}; come back to reality. &
Don't waste time daydreaming about
\HG{impossible things}; come back to reality. &
There is no point in wasting time on
\HG{pie-in-the-sky fantasies}; come back to reality. \\

\textbf{CT} &
Chasing such \HG{pipe dreams} is a waste of time;
come back to reality. &
Don't waste your time daydreaming about
\HG{impossible dreams}; come back to reality. &
Stop \HA{daydreaming} and come back to reality. \\

\rowcolor{hStripe}
\textbf{SP} &
There's no point in wasting time dreaming of
\HG{castles in the air}; come back to reality. &
--- &
Dreaming of \HG{the impossible} is a waste of time;
come back to reality. \\

\textbf{PM} &
There's no point wasting time chasing those
\HG{impossible dreams}; come back to reality. &
It's a waste of time to daydream about a
\HR{perfect sky}; come back to reality. &
There's no point wasting time on
\HA{daydreams}; come back to reality. \\

\rowcolor{hStripe}
\textbf{SD} &
Stop \HA{daydreaming} and come back to reality. &
Stop chasing \HG{pipe dreams} and come back to earth. &
Stop wasting your time on \HG{pipe dreams}
and come back to reality. \\

\textbf{OG} &
There's no point wasting time on such
\HG{pipe dreams}; come back to reality. &
Stop wasting your time on \HG{impossible fantasies}
and come back to reality. &
It's a waste of time to dwell on
\HG{impossible fantasies}; come back to reality. \\

\rowcolor{hStripe}
\textbf{TT} &
--- &
It's no use wasting time on
\HG{pie-in-the-sky fantasies}; come back to reality. &
It's a waste of time to dream of
\HG{the impossible}; come back to reality. \\

\bottomrule
\end{tabularx}

\caption{Prompt-induced semantic variation for
\bng{Aakashkusum} (Medium) using Qwen-3.8-27B.
P: prompting strategy; BN: Standard Bangla;
ROM: Romanized Bangla; CHT: Chittagonian dialect.
Dashes indicate inapplicable strategies.}
\label{tab:qual_prompt_sky}
\end{table}


\begin{table}[!h]
\centering
\qpromptsetup

\begin{tabularx}{\columnwidth}{
    @{}>{\raggedright\arraybackslash}p{0.13\columnwidth}
    >{\raggedright\arraybackslash}X@{}
}
\toprule
\rowcolor{hHeader}
\textbf{Idiom} &
\bng{Aamrha kaeThr eDhik}
(Hog plum wood rice pounder) \\

\textbf{Gloss} &
\bng{Apdar/th} (A useless or incompetent person) \\

\midrule

\textbf{BN} &
\bng{etamaek bllam EkTa kr/mTh echel Een idet,
Aar tuim Een idel EkTa Aamrha kaeThr eDhik.} \\

\textbf{ROM} &
Tomake bollam ekta kormotho chele ene dite,
aar tumi ene dile ekta amra kather dheki. \\

\textbf{CHT} &
\bng{etaJaer k{I}lam Eg/ga kr/mTh epaJa Aain idt,
Aar tu{I} Aain idla Ek/kan AamDa kaeThr eDhik.} \\

\midrule

\textbf{A1} &
I asked you to bring me a working boy and you
brought me a \HG{good for nothing}. \\

\textbf{A2} &
I asked you to bring me an industrious boy,
and instead, you've brought me a
\HG{completely useless fellow}. \\

\textbf{A3} &
I asked you to find a hardworking boy, but you
brought me someone \HG{completely useless}. \\

\bottomrule
\end{tabularx}

\vspace{2pt}

\begin{tabularx}{\columnwidth}{
    @{}>{\raggedright\arraybackslash}p{0.07\columnwidth}
    >{\raggedright\arraybackslash}X
    >{\raggedright\arraybackslash}X
    >{\raggedright\arraybackslash}X@{}
}
\toprule
\rowcolor{hHeader}
\textbf{P} &
\textbf{BN} &
\textbf{ROM} &
\textbf{CHT} \\
\midrule

\textbf{DZ} &
I told you to bring me a diligent boy and you
brought me a \HR{wooden pestle}. &
I told you to bring a \HR{short boy} and if you
bring one, we'll have a story to tell. &
I told you to bring a hardworking man, but you
brought me a \HA{useless piece of driftwood}. \\

\rowcolor{hStripe}
\textbf{FS} &
I told you to bring me a hardworking boy, but you
brought me a \HA{useless piece of wood}. &
I told you to bring a \HA{quiet boy} and if you
bring one, we'll see how it goes. &
I told you to bring a skilled worker, but you
brought a \HA{useless piece of wood}. \\

\textbf{CT} &
I told you to bring me a hardworking boy, but you
brought me a \HA{useless piece of wood}. &
I told you to bring a \HR{comfortable boy},
and if you bring one, we'll take a look at him. &
I told you to bring a hardworking man, but you
brought me a \HA{useless piece of wood}. \\

\rowcolor{hStripe}
\textbf{SP} &
I told you to bring me a diligent boy and you
brought a \HA{lazybones}. &
--- &
I told you to bring a hardworking boy, but you
brought me a \HA{useless piece of wood}. \\

\textbf{PM} &
I told you to send a hardworking boy, but you
brought me a \HA{useless and lazy one}. &
We asked you to bring a \HR{sick boy} and if you
do, we'll keep a promise. &
I told you to bring a strong, capable worker,
but you brought me a \HA{useless, feeble old man}. \\

\rowcolor{hStripe}
\textbf{SD} &
I told you to bring me a hardworking boy, but you
brought me a \HG{useless person}. &
I told you to bring a \HA{quiet boy}, but if you
do, it'll just be a headache for us. &
I told you to bring a skilled worker, but you
brought a \HG{complete incompetent}. \\

\textbf{OG} &
I told you to bring me a hardworking boy and you
brought me a \HG{useless good-for-nothing}. &
I told you to bring a decent boy, but you brought
a \HA{useless piece of wood}. &
I told you to bring a hardworking worker, but you
brought a \HG{useless good-for-nothing}. \\

\rowcolor{hStripe}
\textbf{TT} &
--- &
I told you to bring a quiet boy, but you brought
one who \HR{talks too much}. &
I told you to bring a skilled craftsman, but you
brought a \HA{useless wooden block}. \\

\bottomrule
\end{tabularx}

\caption{Prompt-induced semantic variation for
\bng{Aamrha kaeThr eDhik} (Medium) using Qwen-3.8-27B.
}
\label{tab:qual_prompt_wood}
\end{table}


\begin{table}[!h]
\centering
\qpromptsetup

\begin{tabularx}{\columnwidth}{
    @{}>{\raggedright\arraybackslash}p{0.13\columnwidth}
    >{\raggedright\arraybackslash}X@{}
}
\toprule
\rowcolor{hHeader}
\textbf{Idiom} &
\bng{gteshacna} (Grieving over the past) \\

\textbf{Gloss} &
\bng{Atiit krRtkaer/Jr jnY eshak ba ekhd;
Atiit ibSheJr jnY Anutap}
(Sorrow or regret over past actions or events) \\

\midrule

\textbf{BN} &
\bng{gtsY eshacna nais/t.} \\

\textbf{ROM} &
Gotoshy shochona nasti. \\

\textbf{CHT} &
\bng{gtsY eshacna nais/t.} \\

\midrule

\textbf{A1} &
There is no point in
\HG{grieving over what is past}. \\

\textbf{A2} &
There is no point in
\HG{grieving over what is past}. \\

\textbf{A3} &
There is no use
\HG{mourning what has already happened}. \\

\bottomrule
\end{tabularx}

\vspace{2pt}

\begin{tabularx}{\columnwidth}{
    @{}>{\raggedright\arraybackslash}p{0.07\columnwidth}
    >{\raggedright\arraybackslash}X
    >{\raggedright\arraybackslash}X
    >{\raggedright\arraybackslash}X@{}
}
\toprule
\rowcolor{hHeader}
\textbf{P} &
\textbf{BN} &
\textbf{ROM} &
\textbf{CHT} \\
\midrule

\textbf{DZ} &
There's no point \HG{crying over what's past}. &
That's \HR{old news}. &
There's no use \HG{crying over what's gone}. \\

\rowcolor{hStripe}
\textbf{FS} &
There's no point \HG{crying over spilled milk}. &
There's \HR{no beginning or end} to it. &
There's no point \HG{mourning what's past}. \\

\textbf{CT} &
There's no point \HG{crying over spilled milk}. &
There's no end to the \HR{gossip}. &
What's gone is gone; there's no use
\HG{mourning it}. \\

\rowcolor{hStripe}
\textbf{SP} &
There's no point \HG{crying over spilled milk}. &
--- &
There's no use \HG{crying over spilt milk}. \\

\textbf{PM} &
There's no point \HG{dwelling on what's already gone}. &
\HR{Nothing started yesterday}. &
There's no point \HG{mourning what's already gone}. \\

\rowcolor{hStripe}
\textbf{SD} &
There's no use \HG{grieving over what's past}. &
The \HR{work will never end}. &
There's no use \HG{regretting what's already gone}. \\

\textbf{OG} &
There's no point \HG{crying over what's past}. &
There's no point \HG{dwelling on the past}. &
There's no use \HG{crying over spilt milk}. \\

\rowcolor{hStripe}
\textbf{TT} &
--- &
There's no point \HG{crying over spilled milk}. &
There's no point \HG{grieving over what's past}. \\

\bottomrule
\end{tabularx}

\caption{Prompt-induced semantic variation for
\bng{gteshacna} (Hard) using GPT-6-Luna.
}
\label{tab:qual_prompt_regret}
\end{table}

\endgroup


\end{document}